\documentclass[article]{elsarticle}

\IfFileExists{lineno.sty}{%
\usepackage{lineno}
\modulolinenumbers[5]
}{}
\usepackage{hyperref}
\usepackage{float}
\usepackage{flafter}
\usepackage{placeins}
\usepackage{graphicx}

\IfFileExists{subfig.sty}{\usepackage{subfig}}{}
\IfFileExists{mathrsfs.sty}{\usepackage{mathrsfs}}{}
\usepackage{graphics}
\usepackage{amsmath}
\usepackage{amsfonts}
\usepackage{amssymb}
\usepackage{bbm}
\IfFileExists{optidef.sty}{\usepackage{optidef}}{}
\IfFileExists{cases.sty}{\usepackage[subnum]{cases}}{}
\usepackage{tikz}
\usetikzlibrary{positioning,arrows.meta,fit}

\usepackage{xcolor}
\hypersetup{
    colorlinks=true,
    allcolors=blue
}

\usepackage{booktabs}
\usepackage{longtable}
\IfFileExists{algorithm.sty}{\usepackage{algorithm}}{}
\IfFileExists{algpseudocode.sty}{%
\usepackage[noend]{algpseudocode}
\algdef{SE}[DOWHILE]{Do}{doWhile}{\algorithmicdo}[1]{\algorithmicwhile\ ##1}
}{}
\IfFileExists{multirow.sty}{\usepackage{multirow}}{}

\usepackage[letterpaper, portrait, margin=1in]{geometry}

\usepackage{amsthm}

\theoremstyle{definition}

\makeatletter
\newcommand*{\centerfloat}{%
  \parindent \z@
  \leftskip \z@ \@plus 1fil \@minus \marginparwidth
  \rightskip \leftskip
  \parfillskip \z@skip}
\makeatother

\usepackage{setspace}
\usepackage{natbib}
\usepackage{array}
\IfFileExists{threeparttable.sty}{\usepackage{threeparttable}}{}
\IfFileExists{rotating.sty}{\usepackage{rotating}}{}
\IfFileExists{makecell.sty}{\usepackage{makecell}}{}

\usepackage{url}

\newcommand{\includeresultfigure}[2]{%
  \IfFileExists{#2}{%
    \includegraphics[width=#1]{#2}%
  }{%
    \PackageWarningNoLine{manuscript}{Missing source figure: #2}%
    \fbox{\parbox[c][25mm][c]{\dimexpr#1-2\fboxsep-2\fboxrule\relax}{%
      \centering\footnotesize Missing source figure\\\nolinkurl{#2}}}%
  }%
}

\newsavebox{\measurebox}

\journal{}

\IfFileExists{model2-names.bst}{%
\bibliographystyle{model2-names}
}{%
\bibliographystyle{elsarticle-harv}
}
\biboptions{authoryear}

\begin{document}
\hypersetup{allcolors=blue}
\begin{frontmatter}

\title{Anchored Graph Reinforcement Learning with Optimization Guidance for Real-Time Airport Ground Service Vehicle Dispatching under Flight-Time Uncertainty}

\author[label1,label2]{Xinyun Lao}\ead{xylao@tongji.edu.cn}
\author[label3]{Baichuan Mo}\ead{bmo@tsinghua.edu.cn}
\author[label1,label4]{Zhuojian Zhang}\ead{zhangzhuojian@shairport.com}
\author[label1,label2]{Yu Shen\corref{mycorrespondingauthor}}\ead{yshen@tongji.edu.cn}
\author[label1,label2]{Yuchuan Du}\ead{ycdu@tongji.edu.cn}

\address[label1]{Key Laboratory of Infrastructure Durability and Operation Safety in Airfield of the Civil Aviation Administration of China (CAAC), Tongji University, Shanghai 201804, China}
\address[label2]{College of Transportation, Tongji University, Shanghai 201804, China}
\address[label3]{Department of Civil Engineering, Tsinghua University, Beijing 100190, China}
\address[label4]{Department of Science and Innovation Management, Shanghai Airport (Group) Co., Ltd., Shanghai 200335, China}

\cortext[mycorrespondingauthor]{Corresponding author}

\begin{abstract}

Uncertain flight timing and evolving fleet availability complicate online coordination of heterogeneous airport ground service vehicles. We develop a reinforcement learning framework that refines vehicle selection while preserving learned flight-choice probabilities. A frozen pretrained multilayer perceptron supplies these probabilities, and a bipartite graph attention network ranks feasible vehicles conditional on each candidate flight. During proximal policy optimization, bounded rolling-horizon mixed-integer optimization supplies assignment recommendations, and a reward based on schedule scenarios accounts for delay risk through a finite-scenario upper-tail mean. The deployed policy acts without the optimization expert. Simulations using data from Shanghai Pudong International Airport compare eight PPO configurations trained with four seeds and evaluated on 100 common randomized flight scenarios, together with deep Q-learning, three dispatching heuristics, and adapted GA-Improve and Neural-AGH benchmarks. All evaluated methods complete all required flight services on the tested scenarios. With a 15-min guidance horizon, the fully guided anchored policy reduces the vehicle task-count coefficient of variation (CV) by 34.5\% relative to its guided pretrained anchor, with a mean change in daily schedule margin of $+0.24$~min. Its mean daily schedule margin is 1972.15~min, exceeding GA-Improve by 3.75\% and Neural-AGH trained on this study's objective by 9.05\%. The unanchored guided graph policy increases mean daily schedule margin by 4.86\% and reduces vehicle task-count CV by 57.2\% relative to deep Q-learning. These results support refining conditional vehicle selection to balance task allocation while retaining the timing buffer of a learned flight-choice policy.

\end{abstract}

\begin{keyword}
Airport ground service vehicles; Real-time dispatching; RL; GAT; Rolling-horizon optimization
\end{keyword}

\end{frontmatter}

\section{Introduction}\label{intro}

Airport turnaround operations require heterogeneous ground service vehicles to work to a common schedule. Fuel trucks, catering vehicles, baggage tractors, cleaning vehicles, and other service resources must reach aircraft stands and perform their assigned services within the required time windows \citep{zhou2025review,padron2016biobjective}. Each vehicle assignment affects the current service and the resources available for subsequent flights. These dependencies span equipment types, stand allocation, and multi-skilled handling resources \citep{yao2024stands,krauth2026multiskilled}. Vehicle choices must therefore account for the sequence of services needed to prepare an aircraft for its next operation.

Uncertain arrival and departure times affect service deadlines, while advancing time changes the urgency of unfinished tasks. Dispatched vehicles move between stands, remain unavailable while serving flights, and become available again at different times. At each decision epoch, the dispatcher chooses among compatible, available vehicles using the information then known. A vehicle that can reach one task quickly may also be needed later. An assignment that reduces immediate lateness can change travel and waiting conditions for the remaining fleet. Vehicle selection must account for these effects as task urgency and resource availability change.

Airport scheduling research has addressed these changing conditions in several ways. Simulation-based robust optimization coordinates service-team routing with turnaround schedules \citep{gok2023robust}. Scenario-based ferry management combines advance planning with online adjustment \citep{zhang2025ferry}, and digital-twin approaches update multi-type vehicle schedules as operating information changes \citep{luo2024digitaltwins}. Recovery strategies assess how vehicle failures and service delays affect service start times and routes \citep{bao2026recovery}, while research on turnaround uncertainty considers robust scheduling and collaborative planning \citep{guardo2026robust}. Neural policies and learned search operators also construct and revise ground-handling decisions \citep{wu2023neural,zhou2023learninglns}. Dynamic adaptation is thus already studied, with methods differing in their decision units, planning horizons, and computational roles.

Vehicle selection also affects how work is distributed. Repeatedly assigning the same vehicles can concentrate work even when aggregate service performance is satisfactory. Airport studies have considered vehicle occupancy-time dispersion alongside travel distance \citep{fu2025electric}, and uneven vehicle use together with service and waiting times \citep{feng2025cargo}. Here, we measure workload dispersion using completed task counts, which describe a different aspect of balance from working hours or occupancy time. We ask how vehicle selection can be improved in online ground-service dispatching under randomized flight timing and changing vehicle availability. We assess the resulting operating-day trajectories using service completion, daily schedule margin, vehicle task-count CV, and computational cost.

Our approach preserves learned flight-choice probabilities while refining vehicle selection conditional on each flight. A pretrained multilayer perceptron (MLP) with frozen parameters supplies the flight probability distribution. A trainable bipartite graph attention network (GAT) uses flight--vehicle relations to adjust vehicle selection within each candidate flight. During training, a rolling-horizon mixed-integer programming (MIP) expert provides executable assignments from a bounded look-ahead problem for confidence-weighted supervision. Mean and upper-tail lateness across schedule scenarios supply delay-risk feedback through the reward. These signals support PPO training; deployment uses the learned policy and operational action mask without calling the MIP expert.

The policy factorization constrains vehicle refinement by retaining the anchor's flight probability distribution at a given state. The optimization expert supplies local training advice, and the reward connects dispatch actions to timing risk and operating performance. We compare standalone MLP and GAT policies with anchored variants, separating the source of the pretrained anchor from MIP guidance in the current training run. The experiments test whether refinement improves vehicle task-count balance while retaining a daily schedule margin close to the original anchor, and report training and inference costs. All PPO configurations share the risk-sensitive reward, so these comparisons do not isolate its effect.

\section{Literature review}\label{liter}

Learning-based dispatching methods represent tasks, resources, and their interactions to support decisions in dynamic environments. The representation defines what information a policy uses. Decision decomposition organizes task selection and resource assignment, while policy refinement adapts selected components of an existing policy. Optimization-guided reinforcement learning uses expert decisions during training. Under schedule uncertainty, risk-sensitive learning also accounts for adverse timing outcomes alongside nominal performance.

\subsection{Learning-based dispatching and relational representations}
\label{sec:liter_learning}

Learning-based scheduling policies map operating information to routing or dispatch decisions. For airport ground handling, \citet{wu2023neural} formulate a multi-fleet routing problem with precedence, time-window, and capacity constraints, then train an attention-based policy through reinforcement learning. In their real-time experiments, new flights are revealed during execution and unserved flights are rescheduled. \citet{wang2025hybridfleet} apply PPO to mixed electric and fuel-powered ground support fleets, accounting for scheduling, energy use, and fleet composition. Learned policies can therefore support dynamic airport operations, but their decision representations determine whether they construct routes, revise schedules, or select individual assignments.

Several approaches explicitly represent dependencies among tasks and resources. \citet{cheng2025attention} use a conditional task graph for service dependencies and stochastic task generation, and a Transformer-based policy for sequential decisions. \citet{liu2026multiagent} combine graph-attention state encoding with priority-aware conflict resolution and dynamic task processing in a multi-agent scheduling framework. For electric ground-handling vehicles, \citet{li2025mamba} combine MAMBA representations with attention over vehicle states, service history, and charging constraints. Such representations describe which resources can serve a task and how a decision affects later resource availability, relations that isolated task attributes do not explicitly encode.

Other scheduling domains distinguish task information from resource information. \citet{zhang2020dispatch} learn job-shop dispatching rules using graph representations and deep reinforcement learning. Flexible job-shop scheduling also requires selecting a resource for each operation; \citet{wang2024dualattention} use separate attention mechanisms for operation and machine information. Graph attention has been applied to multi-objective scheduling with makespan and machine-load criteria \citep{li2025multiobjective}. For train rescheduling, \citet{zhang2026platforms} combine graph attention and graph isomorphism networks to represent train, track, and route relations in masked PPO. These studies motivate representing task attributes and resource states separately, along with the cost or feasibility of each pairing.

For airport dispatching, these relations include service compatibility, vehicle location and availability, travel time, and slack to the current service deadline. A task--vehicle bipartite graph supplies this information to a policy that scores assignments. The graph alone, however, does not determine which parts of an existing decision rule remain fixed as assignment scores change. Preserving a learned flight probability distribution requires a separate policy constraint. Graph-based vehicle scoring therefore needs to be considered together with policy decomposition.

\subsection{Decision decomposition and policy refinement}
\label{sec:liter_refinement}

Scheduling methods often separate task choice from resource choice. In the hierarchical framework of \citet{lei2022hierarchical} for dynamic flexible job-shop scheduling, lower-level policies select operations and assign machines. \citet{wan2024metapath} use a dual-MDP representation with heterogeneous graph features for operation selection and machine allocation. \citet{wang2025hierarchicaltransport} use hierarchical agents to make job, machine, and transportation-robot decisions. Decomposition allows these components to use different information and learning objectives, and makes it possible to identify whether a policy modification changes task ordering, resource allocation, or both.

A staged decision process alone does not preserve a pretrained probability distribution. In a joint policy over candidate rows and vehicles, each row's probability is the sum of its feasible vehicle-assignment probabilities. Changing vehicle scores under global normalization can change this row marginal. Preserving the marginal requires an explicit constraint in the policy factorization, even if selection proceeds row first and vehicle second. Here, each row represents a candidate flight, and the preserved quantity is its flight-choice probability. Individual service requirements remain separate physical tasks, with their selection also depending on vehicle type.

In residual reinforcement learning, \citet{johannink2019residual} combine a retained base controller with a learned correction. In transportation control, \citet{yi2026integrated} use deep reinforcement learning to select linear-controller parameters, then correct those parameters to satisfy string-stability conditions before calculating vehicle acceleration. Both approaches allow learned adaptation around an explicitly retained structure. What is retained depends on the application: a controller's stability condition and a dispatch policy's flight probability distribution constrain different aspects of the decision process.

Feasibility imposes a further constraint. The invalid-action masking mechanism studied by \citet{huang2022masking} restricts policy probabilities to admissible actions while retaining policy-gradient learning. In airport planning, \citet{wang2026semantic} explicitly encode operational dependencies and task--vehicle feasibility relations before constraint-gated planning. A dispatch mask excludes unavailable vehicles or incompatible service assignments; it does not specify how probability is distributed among the remaining tasks and vehicles. Masking determines which choices are currently executable, while decomposition determines decision order and refinement determines which behavior is retained.

Our anchored policy freezes a pretrained MLP that supplies the flight probability distribution and learns a GAT-based correction to conditional vehicle selection. The MLP also supplies the base assignment logits used to compute the conditional vehicle distribution. This construction holds flight probabilities fixed at a given state while allowing vehicle probabilities to change. Different vehicle choices can lead to different subsequent states, so this local property does not guarantee the same operating-day trajectory or daily schedule margin. We assess those outcomes empirically against the original anchor.

\subsection{Optimization-guided reinforcement learning}
\label{sec:liter_guidance}

Learning can guide an optimization solver or use its solutions as training data. In the first approach, \citet{gasse2019exact} represent mixed-integer programs as variable--constraint bipartite graphs and imitate strong branching to improve decisions within a solver. For job-shop scheduling, \citet{sun2024constraint} use supervised predictions to determine variable ordering in constraint programming. Both learned components guide a search that depends on the solver. They decide how to solve the optimization problem, with the solver still needed to produce an executable operating action.

Airport scheduling also uses learning to guide search and reoptimization. \citet{zhou2023learninglns} use a bipartite graph convolutional network and imitation learning to select variable groups for reoptimization, with a solver as the repair operator. They select improving demonstrations for training, explicitly accounting for demonstration quality. \citet{wang2026integrated} use PPO to control adaptive large neighborhood search for ground-handling routing and scheduling. The data-driven matheuristic of \citet{dupaquis2026matheuristic} retains optimization to construct catering schedules for heterogeneous vehicles and qualified drivers. In these hybrid methods, learning directs the search while optimization remains part of schedule generation at deployment.

A second approach uses expert decisions to train a policy that later acts directly. \citet{hester2018demonstrations} combine demonstration-based supervision with reinforcement learning and prioritized replay to learn from both expert behavior and environment interaction. In scheduling, \citet{nahhas2024imitation} train an imitation policy on experience generated by NSGA-III. \citet{vanremmerden2025offline} learn masked dispatch policies offline from scheduling solutions, including constraint-programming demonstrations, and examine noisy demonstration data. Imitation-bootstrapped reinforcement learning also uses expert behavior to guide exploration and value-target construction \citep{hu2024bootstrapped}. These methods generate demonstrations at different stages, assess their quality differently, and vary in whether learning continues through environment interaction.

With a limited planning horizon, an expert's optimization target depends on the tasks, resource states, and cost terms included in the local problem. Several assignments may have similar costs, and a planned assignment may not yet be executable through the deployed action space. Supervision must therefore account for the information used by the expert and map its recommendations to the learner's feasible actions. Closer agreement with a local expert does not establish the quality of the resulting full-day schedule.

In our framework, rolling-horizon task--vehicle matching supplies executable assignment labels during PPO training. Confidence weights regulate each label's influence, and the supervision coefficient decreases over training. The same guidance mechanism can train an MLP, a GAT, or a policy with a frozen flight anchor. Guidance during anchor pretraining is accounted for separately from guidance during subsequent refinement. The expert's computation is confined to training; deployed policy inference does not invoke it.

\subsection{Risk-sensitive learning under schedule uncertainty}
\label{sec:liter_risk}

Uncertain scheduling methods represent future operating conditions in different ways. Scenario-based airport ferry management evaluates decisions across alternative realizations and combines planning with online adjustment \citep{zhang2025ferry}. For flexible job shops with random job arrivals, \citet{yang2025dynamic} learn to select dispatching rules under a total-tardiness objective. \citet{smit2025stochastic} use attention to process sampled scenarios for stochastic flexible job-shop scheduling, with expected makespan or value-at-risk objectives. In bus scheduling, \citet{li2026adversarialbus} train a rescheduling policy against adversarial perturbations in running times. These methods incorporate uncertainty through scenario representations, expected-loss objectives, or adversarial training.

The choice of risk measure determines which outcomes receive more weight. CVaR assesses adverse tail losses, complementing measures of average outcomes \citep{rockafellar2000cvar}. \citet{chow2015risk} use CVaR optimization for risk-sensitive and robust decisions in an MDP setting. \citet{ni2024robust} combine CVaR-based control with ambiguity in the transition model, while \citet{su2025totalreward} study risk-averse learning with entropic measures over accumulated returns. These formulations differ in both the uncertainty model and the level at which risk is measured. A tail-loss measure for one assignment, a risk objective for an accumulated return, and robustness to transition-model ambiguity impose different requirements on learning and evaluation.

For vehicle selection under uncertain flight timing, risk feedback can be constructed from the effect of alternative reference times on service deadlines. Each reference-time scenario changes the predicted positive lateness of a task--vehicle assignment. Scenario-average lateness describes its typical exposure within that set, while a tail statistic gives additional weight to less favorable timing conditions. Keeping these quantities tied to the same assignment allows them to enter a reward alongside realized system performance. The interpretation depends on the scenario construction and on the loss being aggregated, so the risk signal must be stated at that level.

The reward combines nominal lateness, scenario-based mean and tail lateness, system shaping, and terminal performance. The finite-scenario upper-tail component provides assignment-level feedback without a CVaR guarantee for total operating-day delay. All experimental PPO configurations use this reward, so their comparisons assess policy representation, anchoring, and guidance without isolating the risk component's contribution. Service completion, daily schedule margin, vehicle task-count CV, and inference time describe complementary aspects of operational performance.

The proposed framework combines these methods to refine conditional vehicle selection. The anchor retains the learned flight probability distribution, the graph branch uses relational information to adjust vehicle selection, the task--vehicle matching expert provides local supervision, and the reward links assignments to schedule risk and operating outcomes. Section~\ref{sec:method} describes how these components are integrated, and the case study evaluates the resulting trade-offs between daily schedule margin and vehicle task-count CV.

\section{Methodology}
\label{sec:method}
\begingroup
\color{black}

We develop a real-time dispatch framework that combines learned flight priorities with relational vehicle selection. At each decision epoch, a frozen MLP anchor supplies a probability distribution over candidate flights, and a trainable bipartite GAT refines vehicle selection conditional on each flight. This factorization preserves the anchor's flight probabilities at the same observation while allowing vehicle assignments to improve. During training, rolling-horizon MIP recommendations supplement PPO updates, and a scenario-based reward accounts for schedule uncertainty. Deployment requires only the neural policy and feasibility mask.

Figure~\ref{fig:overall_framework} summarizes the framework. The following subsections formulate the dispatch problem, define the graph and anchored policies, and describe the reward, optimization guidance, and training procedure. Notation is summarized in \ref{app:notation}.

\begin{figure}[!htb]
\centering
\includegraphics[width=0.9\textwidth]{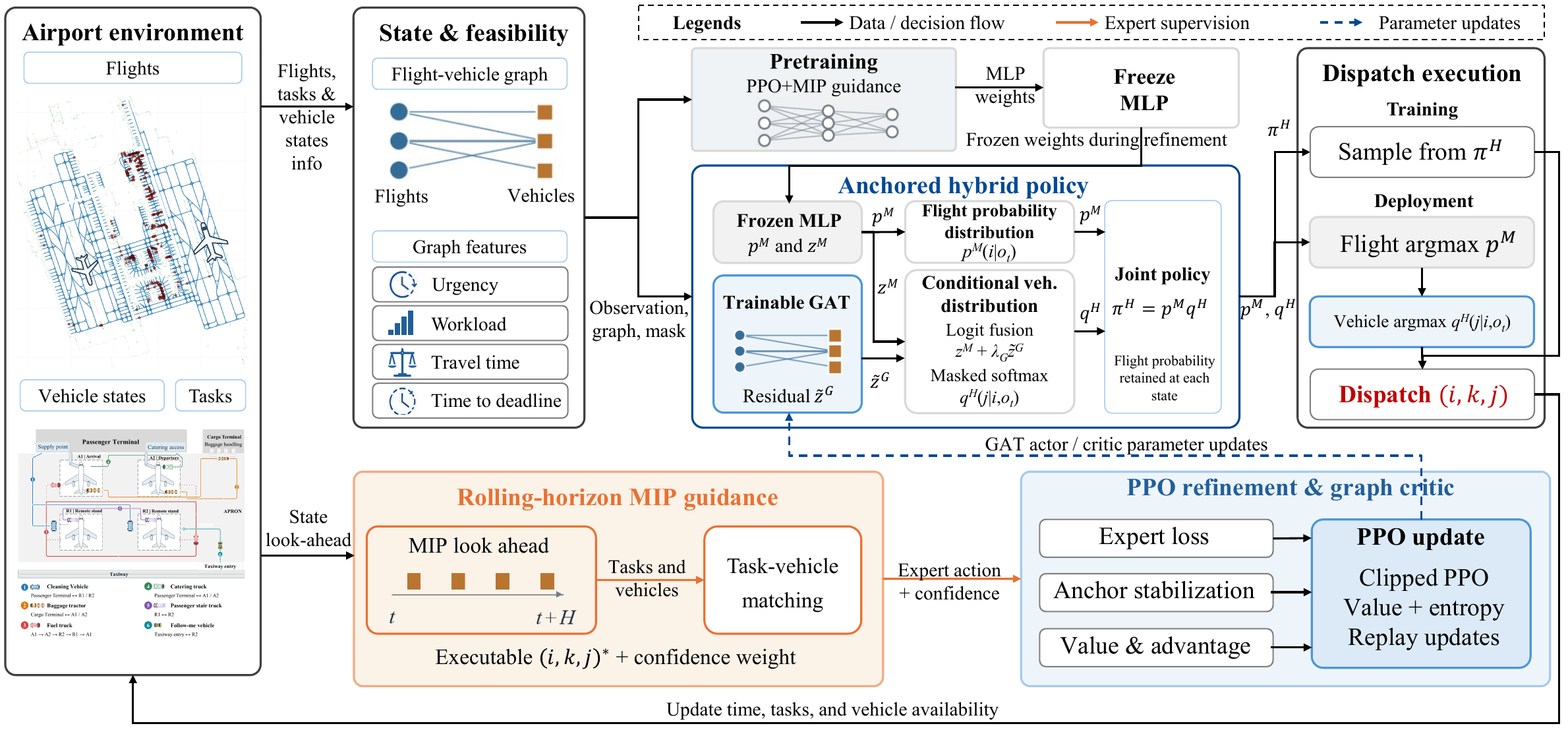}
\input{caption.tex}
\label{fig:overall_framework}
\end{figure}

\FloatBarrier
\subsection{Dynamic Dispatch Formulation}
\label{sec:method_problem}

Let $\mathcal I$, $\mathcal J$, and $\mathcal K$ denote flights, vehicles, and service types. Flight $i$ requires services $\mathcal K_i^{\mathrm R}\subseteq\mathcal K$, each defining a task $(i,k)$. At physical time $\tau_t$, its nominal reference time $\bar\xi_{i,t}$ determines the service deadline:

\begin{equation}
\delta_{ik,t}=\bar{\xi}_{i,t}-\Delta_k .
\label{eq:main_deadline}
\end{equation}

Here $\Delta_k$ is the required lead time before the relevant arrival or departure event. The deadline applies to vehicle arrival and service start; service duration determines when the vehicle becomes available again. In the experiments, reference times are randomized at the start of each operating day and then held fixed. The epoch index is retained for consistency with the dispatch state; urgency changes as physical time advances and services are assigned.

The dispatcher releases a flight relative to its earliest required-service deadline, while the teacher also uses service-specific look-ahead boundaries:

\begin{equation}
\begin{aligned}
\varrho_{ik,t}&=\delta_{ik,t}-\Omega_k,\\
\delta^{\mathrm{flt}}_{i,t}&=\min_{k\in\mathcal{K}_i^{\mathrm{R}}}\delta_{ik,t},
\qquad \varrho_{i,t}=\delta^{\mathrm{flt}}_{i,t}-\Omega.
\end{aligned}
\label{eq:main_release_time}
\end{equation}

Here $\Omega_k$ is the service-specific look-ahead time and $\Omega$ is the common flight-release look-ahead time. The set $\mathcal P_t$ contains unfinished, unassigned services, and $\mathcal R_t$ contains those whose flight has been released, $\varrho_{i,t}\le\tau_t$. Once assigned, a task leaves these sets even while travel or service continues. Vehicle $j$ supplies types $\mathcal K_j^{\mathrm V}$, with compatibility $\chi_{ijk}=\mathbbm{1}\{k\in\mathcal K_i^{\mathrm R}\cap\mathcal K_j^{\mathrm V}\}$. Its next-available time $b_{j,t}$ defines the idle set $\mathcal J_t^0=\{j:b_{j,t}\le\tau_t\}$.

The full simulator state $S_t$ records the flight schedule, service assignments and completions, vehicle locations, and ongoing plans. The policy receives a candidate-based observation,

\begin{equation}
o_t=
\left(g_t,\{x_{i,t}^{\mathrm{F}}\}_{i\in\mathcal{I}_t^{\mathrm{C}}},
\{x_{j,t}^{\mathrm{V}}\}_{j\in\mathcal{J}_t^{\mathrm{C}}},
\{c_{ij,t}^{\mathrm{obs}}\}_{i\in\mathcal{I}_t^{\mathrm{C}},j\in\mathcal{J}_t^{\mathrm{C}}}\right).
\label{eq:main_state}
\end{equation}

where $g_t$ summarizes system conditions, $x_{i,t}^{\mathrm F}$ and $x_{j,t}^{\mathrm V}$ describe flights and vehicles, and $c_{ij,t}^{\mathrm{obs}}$ indicates idle compatibility with an unassigned service. This truncated observation need not be Markov. For action $a_t=(i,j)$, the environment selects the highest-priority unassigned compatible service $k=\varkappa(i,j,S_t)$, producing physical dispatch $(i,k,j)$. Thus, vehicle selection can also determine which service is performed.

Predicted signed lateness for a compatible service--vehicle pair is

\begin{equation}
\hat{d}_{ijk,t}
=
\tau_t+c(n_{j,t},\ell_i,\tau_t)-\delta_{ik,t},
\qquad \forall\,(i,k)\in\mathcal{R}_t,\quad j\in\mathcal{J}_t^0.
\label{eq:main_lateness}
\end{equation}

where $n_{j,t}$ is the vehicle location, $\ell_i$ is the flight stand, and $c(n_{j,t},\ell_i,\tau_t)$ is the travel time under current network conditions. Positive values indicate predicted late arrival. The feasible action set is

\begin{equation}
\mathcal{A}(S_t)=\{(i,j):j\in\mathcal{J}_t^0,\ n_{j,t}\text{ is valid},\
\exists k\text{ with }(i,k)\in\mathcal{R}_t,\ \chi_{ijk}=1\}.
\label{eq:main_feasible_set}
\end{equation}

so a dispatch requires an idle vehicle at a valid location and a released, unassigned compatible service. The policy maximizes discounted operating performance subject to this feasibility restriction:

\begin{equation}
\max_{\pi}
\;
\mathbb{E}_{\pi}
\left[
\sum_{t=0}^{T-1}\gamma^t r_t
\right],
\qquad
\text{s.t.}\quad
\pi(a\mid O(S))=0,\;\forall a\notin\mathcal{A}(S),
\label{eq:main_objective}
\end{equation}

Here $r_t$ combines assignment quality, system delay, and terminal completion and balance, as defined in Section~\ref{sec:method_learning}. When the candidate action set is empty, time advances automatically to a decision point or termination. Exact release and service-selection conventions are given in \ref{app:dispatch_details}.

\subsection{Masked Dispatch Policy}
\label{sec:method_policy}

The policy retains up to $N_C$ released candidate flights, ordered by earliest required-service deadline and then by the number of unassigned services. Each row represents a flight, rather than an individual service. The vehicle-node set $\mathcal J_t^{\mathrm C}$ contains all real vehicles, including busy vehicles that contribute context but cannot currently be dispatched. The feasible candidate actions and mask are

\begin{equation}
\mathcal{A}^{\mathrm{C}}(S_t)
=\{(i,j)\in\mathcal{A}(S_t):i\in\mathcal{I}_t^{\mathrm{C}},\ j\in\mathcal{J}_t^{\mathrm{C}}\},
\qquad m_{ij,t}=\mathbbm{1}\{(i,j)\in\mathcal{A}^{\mathrm{C}}(S_t)\}.
\label{eq:main_candidate_vehicle_action_set}
\end{equation}

The resulting bipartite graph connects candidate flights to feasible vehicles:

\begin{equation}
\mathcal{G}_t=(\mathcal{I}_t^{\mathrm{C}},\mathcal{J}_t^{\mathrm{C}},\mathcal{E}_t),
\qquad \mathcal{E}_t=\{(i,j):m_{ij,t}=1\}.
\label{eq:main_graph}
\end{equation}

Flight features summarize deadline slack and service status; vehicle features describe availability, location, and completed workload. Edge features represent compatibility, travel time, availability gap, and a flight-level lateness proxy. These relations allow the policy to evaluate a vehicle in the context of competing flight demands. Figure~\ref{fig:dispatch_graph} illustrates the feasible edges.

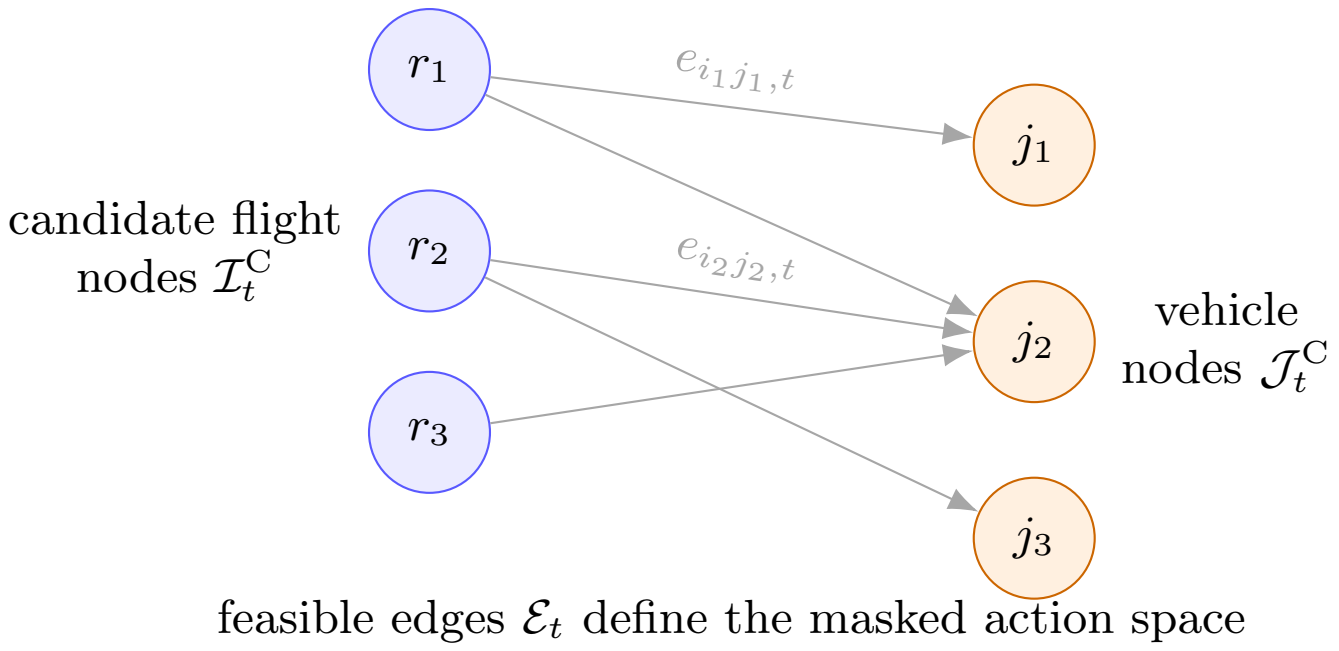
\begin{figure}[!htb]
\centering
\begin{tikzpicture}[
    font=\small,
    task/.style={circle,draw=blue!65,fill=blue!8,minimum size=8mm,inner sep=1pt},
    veh/.style={circle,draw=orange!80!black,fill=orange!12,minimum size=8mm,inner sep=1pt},
    edge/.style={-{Latex[length=2mm]},gray!70},
    lab/.style={align=center}
]
\node[task] (r1) at (0,2.0) {$r_1$};
\node[task] (r2) at (0,0.8) {$r_2$};
\node[task] (r3) at (0,-0.4) {$r_3$};
\node[veh] (v1) at (4,1.5) {$j_1$};
\node[veh] (v2) at (4,0.2) {$j_2$};
\node[veh] (v3) at (4,-1.1) {$j_3$};
\draw[edge] (r1) -- node[above,sloped] {$e_{i_1j_1,t}$} (v1);
\draw[edge] (r1) -- (v2);
\draw[edge] (r2) -- node[above,sloped] {$e_{i_2j_2,t}$} (v2);
\draw[edge] (r2) -- (v3);
\draw[edge] (r3) -- (v2);
\node[lab,anchor=east] at (-0.45,0.8) {candidate flight\\nodes $\mathcal{I}_t^{\mathrm{C}}$};
\node[lab,anchor=west] at (4.45,0.2) {vehicle\\nodes $\mathcal{J}_t^{\mathrm{C}}$};
\node[lab] at (2,-1.65) {feasible edges $\mathcal{E}_t$ define the masked action space};
\end{tikzpicture}
\caption{Bipartite flight--vehicle graph at a decision epoch. Rows $r_1,r_2,r_3$ represent candidate flights, and edges connect currently feasible assignments carrying features $e_{ij,t}$. Real vehicles without feasible edges remain available to graph pooling.}
\label{fig:dispatch_graph}
\end{figure}

An edge-aware GAT, based on the attention mechanism of \citet{velickovic2018gat}, exchanges messages between feasible neighbours to obtain flight embeddings $h_{i,t}^{\mathrm F}$ and vehicle embeddings $h_{j,t}^{\mathrm V}$. Pooling these embeddings with the global features yields graph context $h_t^G$. The shared actor scores flight--vehicle pairs, while the critic estimates the state value:

\begin{equation}
\begin{aligned}
z_{\theta,ij}(o_t)
&=f_{\theta}^{\mathrm{A}}(h_{i,t}^{\mathrm{F}},h_{j,t}^{\mathrm{V}},e_{ij,t},h_t^G),\\
V_{\phi}(o_t)
&=f_{\phi}^{\mathrm{V}}(h_t^G).
\end{aligned}
\label{eq:main_actor_critic}
\end{equation}

The action mask is applied before normalization:

\begin{equation}
\pi_{\Theta}(a\mid o_t)
=
\frac{
\exp\{z_{\theta,a}(o_t)\}\mathbf{1}\{a\in\mathcal{A}^{\mathrm{C}}(S_t)\}
}{
\sum_{b}
\exp\{z_{\theta,b}(o_t)\}\mathbf{1}\{b\in\mathcal{A}^{\mathrm{C}}(S_t)\}
}.
\label{eq:main_masked_policy}
\end{equation}

where $z_{\theta,a}$ is the actor logit for $a=(i,j)$. Infeasible actions receive zero probability; the network learns to rank feasible assignments. This defines the standalone graph distribution $\pi^G$. The MLP anchor uses the same masked normalization with its own logits. Feature definitions, graph encoding, and logit standardization are specified in \ref{app:graph_details}.

\FloatBarrier

\subsection{Anchored Hybrid Policy}
\label{sec:method_anchor}

A globally normalized graph policy can improve vehicle allocation while also changing flight priorities. The anchored policy separates these decisions: an MLP pretrained with PPO and MIP guidance fixes flight probabilities, and a trainable GAT refines vehicle choice within each flight. Only the graph encoder, actor, and critic are updated during refinement.

For feasible action $(i,j)$, let $z^M_{ij,t}$ and $z^G_{ij,t}$ be the anchor and graph logits. The anchor distribution $\pi^M$ gives the flight marginal, while the fused logits combine its assignment preferences with a graph correction:

\begin{equation}
\begin{aligned}
p^M(i\mid o_t)&=\sum_{j:(i,j)\in\mathcal{A}^{\mathrm{C}}(S_t)}\pi^M(i,j\mid o_t),\\
z^H_{ij,t}&=z^M_{ij,t}+\lambda_G\widetilde z^G_{ij,t},
\end{aligned}
\label{eq:main_anchor_logits}
\end{equation}

Here $\lambda_G\ge0$ controls fusion, and $\widetilde z^G_{ij,t}$ is standardized over the current observation's feasible edges to control the scale of the graph correction. The fused conditional vehicle distribution and joint policy are

\begin{equation}
\begin{aligned}
q^H(j\mid i,o_t)
&=\frac{\exp(z^H_{ij,t})}{\sum_{j':(i,j')\in\mathcal{A}^{\mathrm{C}}(S_t)}\exp(z^H_{ij',t})},\\
\pi^H(i,j\mid o_t)
&=p^M(i\mid o_t)\,q^H(j\mid i,o_t).
\end{aligned}
\label{eq:main_anchor_fusion}
\end{equation}

Because each conditional distribution sums to one, $\sum_j\pi^H(i,j\mid o_t)=p^M(i\mid o_t)$. Graph updates therefore preserve the anchor's flight probabilities at the same observation and mask. Setting $\lambda_G=0$ recovers the anchor's masked joint distribution. Logit standardization is defined in \ref{app:graph_details}.

Training samples from $\pi^H$. Deterministic deployment selects a flight by $\arg\max_i p^M(i\mid o_t)$ and then a feasible vehicle by $\arg\max_j q^H(j\mid i,o_t)$. The environment executes service $k=\varkappa(i,j,S_t)$. Although the marginal is preserved locally, vehicle choices affect service selection and subsequent states; full-day timing and balance are therefore evaluated empirically in Section~\ref{sec:case_results}.

\subsection{Reward Design}
\label{sec:method_learning}

The reward links dispatch decisions to performance at three time scales: individual assignments, system transitions, and the completed operating day:

\begin{equation}
r_t
=
r_t^{\mathrm{A}}
+
r_t^{\mathrm{S}}
+
\mathbf{1}\{t=T-1\}r_T^{\mathrm{E}},
\label{eq:main_reward}
\end{equation}

Here $r_t^{\mathrm A}$ rewards assignment quality, $r_t^{\mathrm S}$ provides system-level feedback, and $r_T^{\mathrm E}$ evaluates terminal completion, delay, and balance.

Schedule uncertainty enters the assignment reward through reference-time scenarios $\xi_{i,t}^{(m)}=\bar\xi_{i,t}+\varepsilon_{i,t}^{(m)}$. Each scenario shifts the service deadline and yields predicted lateness $\hat d_{ijk,t}^{(m)}$. The risk statistic combines the mean positive lateness with a finite-scenario upper-tail mean:

\begin{equation}
\mathcal{L}_{ijk,t}^{\mathrm{risk}}
=
(1-\zeta)\frac{1}{M}\sum_{m=1}^{M}[\hat d_{ijk,t}^{(m)}]_+
+\zeta\,\operatorname{UTM}_{\alpha_R}
\left(\{[\hat d_{ijk,t}^{(m)}]_+\}_{m=1}^{M}\right),
\label{eq:main_risk_lateness}
\end{equation}

The weight $\zeta\in[0,1]$ controls emphasis on adverse scenarios, and $\operatorname{UTM}_{\alpha_R}$ averages the worst-ranked values under the rule in \eqref{eq:appB_empirical_cvar}. This finite-sample statistic represents assignment-level tail severity; it does not imply a CVaR guarantee for total operating-day delay. Nominal lateness and scenario risk are blended as

\begin{equation}
d^{\mathrm{eff}}_{ijk,t}
=
(1-\lambda_R)[\hat d_{ijk,t}]_+
+\lambda_R\mathcal{L}_{ijk,t}^{\mathrm{risk}},
\qquad
\lambda_R\in[0,1],
\label{eq:main_effective_lateness}
\end{equation}

where $\lambda_R$ controls the contribution of scenario risk. The deterministic penalty is recovered at $\lambda_R=0$; at $\lambda_R=1$, only the scenario statistic is used. An assignment can thus incur a risk penalty even when its nominal predicted lateness is small.

For selected service $k=\varkappa(i,j,S_t)$, the raw assignment reward is
\begin{equation}
\widehat r_t^{\mathrm A}
=\omega_k\left[f_E([-\hat d_{ijk,t}]_+)-f_L(d^{\mathrm{eff}}_{ijk,t})\right]
-\lambda_O\mathcal H_{\kappa,t}.
\label{eq:main_assignment_reward}
\end{equation}
The priority weight $\omega_k$ scales bounded earliness and lateness functions $f_E$ and $f_L$. The term $\mathcal H_{\kappa,t}$ charges for consuming the last or second-to-last idle vehicle of type $\kappa$ when near-future demand remains. It discourages early assignments that exhaust a scarce vehicle type. Its exact form and the clipping that produces $r_t^{\mathrm A}$ are given in \ref{app:reward_details}.

System-level feedback uses aggregate signed delay over completed flights:

\begin{equation}
D_t=\sum_{i\in\mathcal{I}_t^{\mathrm{done}}}d_{i,t},
\qquad
d_{i,t}=\max_{k\in\mathcal{K}_i^{\mathrm{R}}}d_{ik,t},
\label{eq:main_cumulative_delay}
\end{equation}

where $d_{ik,t}=\tau_{ik}^{\mathrm{arr}}-\delta_{ik,t}$ is service-start delay and each flight is evaluated through its least timely required service. Service-start times and deadlines are fixed once a service starts within the simulated operating day. Changes in the aggregate $D_t$ reflect newly completed flights. The raw shaping signal is

\begin{equation}
\widehat r_t^{\mathrm{S}}
=
F_{\Delta}(D_{t+1}-D_t)
+F_{P}(D_{t+1})
+\eta\left(U(S_t)-\gamma U(S_{t+1})\right),
\label{eq:main_system_reward}
\end{equation}

The bounded function $F_\Delta$ rewards delay reduction, while $F_P$ penalizes persistent positive delay and provides a capped bonus for aggregate earliness. The urgency score $U(S_t)$ summarizes unfinished flights, accumulated delay, and imminent pending services. Its reduction supplies dense feedback, weighted by $\eta\ge0$. The component functions and their separate clipping are specified in \ref{app:reward_details}.

Terminal performance is evaluated by
\begin{equation}
\begin{aligned}
r_T^{\mathrm E}={}&-\lambda_{\mathrm{comp}}(1-\rho^{\mathrm C})^2+F_D(D^{\mathrm{tot}})\\
&-\lambda_d[\mathrm{CV}_d-\bar c_d]_+
-\lambda_n[\mathrm{CV}_n-\bar c_n]_+\\
&+\mathbbm{1}\{\mathrm{timeout}_T,\ \rho^{\mathrm C}<1\}p_{\mathrm{to}}.
\end{aligned}
\label{eq:main_terminal_reward}
\end{equation}
Here $\rho^{\mathrm C}=|\mathcal I_T^{\mathrm{done}}|/|\mathcal I|$ is the flight-completion ratio and $D^{\mathrm{tot}}=D_T$. The nonincreasing utility $F_D$ rewards aggregate earliness and penalizes delay. The coefficients $\mathrm{CV}_d$ and $\mathrm{CV}_n$ measure completed-flight delay dispersion and vehicle task-count imbalance; penalties apply only above thresholds $\bar c_d$ and $\bar c_n$. A negative penalty $p_{\mathrm{to}}$ additionally applies when the time limit leaves services incomplete. These terms penalize incomplete service and delay or workload dispersion above the specified thresholds, with a bounded terminal bonus for aggregate earliness. Numerical settings and boundary conventions are given in \ref{app:case_parameters} and \ref{app:reward_details}.

\subsection{Rolling-Horizon Optimization Guidance}
\label{sec:main_mip_guidance}

During training, a rolling-horizon optimizer supplies local assignment recommendations to supplement PPO's trajectory feedback. The teacher uses the known operating-day schedule and ongoing service plans in $S_t$, including near-future releases and vehicle availability. The deployed policy receives only its truncated observation and current mask. This training-time information advantage is removed at deployment, when no optimization is invoked.

For horizon $H$, the teacher selects at most $K_H$ unfinished, unassigned service tasks by deadline and priority, together with vehicles available before $\tau_t+H$. The resulting sets $\mathcal R_t^H$ and $\mathcal J_t^H$ define a bounded one-step matching problem:

\begin{equation}
\begin{aligned}
\min_{x,u}\quad
&
\sum_{(i,k)\in\mathcal{R}_t^{H}}
\sum_{j\in\mathcal{J}_t^{H}}
C_{ijk,t}x_{ijk}
+
\sum_{(i,k)\in\mathcal{R}_t^{H}}P_{ik,t}u_{ik} \\
\text{s.t.}\quad
&
\sum_{j\in\mathcal{J}_t^{H}}x_{ijk}+u_{ik}=1,
\qquad \forall (i,k)\in\mathcal{R}_t^{H},\\
&
\sum_{(i,k)\in\mathcal{R}_t^{H}}x_{ijk}\le 1,
\qquad \forall j\in\mathcal{J}_t^{H},\\
&
x_{ijk}\le \chi_{ijk},
\qquad \forall (i,k),j,\\
&
x_{ijk}\in\{0,1\},\quad u_{ik}\in\{0,1\}.
\end{aligned}
\label{eq:main_mip}
\end{equation}

Here $x_{ijk}=1$ assigns vehicle $j$ to service $(i,k)$ and $u_{ik}=1$ defers that service. Each task is assigned or deferred, each vehicle receives at most one task, and compatibility is enforced by $\chi_{ijk}$. The cost $C_{ijk,t}$ balances predicted lateness, earliness, travel, workload, and service priority using normalized components. The urgency-dependent penalty $P_{ik,t}$ discourages deferral of imminent services. Task selection and the complete cost definitions are given in \ref{app:teacher_details}.

Only recommendations executable at the current decision epoch become labels. The service must be released and unassigned, and the vehicle idle and compatible; it must also satisfy $k=\varkappa(i,j,S_t)$ so the supervised action executes the service evaluated by the teacher. The lowest-cost accepted pair gives $(i^\star,k^\star,j^\star)$. If none is accepted, no supervision is applied. When the expert flight is outside the candidate list, a separate supervised observation is constructed; PPO rollouts retain their original observations and masks.

The local cost gap $G_t$ between the two best accepted pairs determines confidence:

\begin{equation}
w_t^{\mathrm{MIP}}
=
\min\left\{1,\frac{G_t}{\bar{G}}\right\},
\label{eq:main_mip_weight}
\end{equation}

where $\bar G>0$ scales the gap and a single accepted pair receives weight one. This is a heuristic confidence measure within the returned matching, rather than a global MIP optimality gap. Its influence decreases over training episode $e$:

\begin{equation}
c_S(e)=c_S^0\exp(-\kappa e).
\label{eq:main_supervised_annealing}
\end{equation}

where $c_S^0$ and $\kappa$ control initial supervision and decay. Label acceptance and supervised-observation construction are detailed in \ref{app:teacher_details}.

\subsection{Policy Optimization}
\label{sec:main_optimization}

The trainable parameters $\Theta=(\omega,\theta,\phi)$ belong to the graph encoder, edge-scoring actor, and critic. The anchor remains frozen in evaluation mode. On-policy rollouts use PPO with generalized advantage estimation \citep{schulman2017ppo,schulman2015gae}; the standard surrogate and value targets are defined in \ref{app:ppo_details}. For the anchored policy, the training objective is
\begin{equation}
\begin{aligned}
\mathcal L^H(\Theta)={}&-L^{\mathrm{clip}}(\Theta)
+c_V L^{\mathrm V}(\Theta)-c_H L^H(\Theta)\\
&+c_S(e)L^{\mathrm{sup},H}(\Theta)
+c_{\mathrm{KL}}\mathbb E_{o\in\mathcal B}
D_{\mathrm{KL}}\!\left(\pi^M(\cdot\mid o)\Vert\pi^G(\cdot\mid o)\right).
\end{aligned}
\label{eq:main_ppo_loss}
\end{equation}
The PPO ratio and entropy use $\pi^H$, while the KL term stabilizes the standalone graph distribution $\pi^G$ relative to the anchor. The term $L^{\mathrm{clip}}$ is the clipped policy-improvement surrogate, $L^{\mathrm V}$ is the critic mean squared error, and $L^H$ is feasible-action entropy. The nonnegative coefficients weight value fitting, exploration, supervision, and stabilization.

For valid expert labels $\mathcal B_M$, the confidence-weighted loss supervises both the fused and standalone graph distributions:

\begin{equation}
\begin{aligned}
L^{\mathrm{sup},H}(\Theta)=-\frac{1}{|\mathcal{B}_M|}
\sum_{t\in\mathcal{B}_M}w_t^{\mathrm{MIP}}\big[&\log\pi^H(a_t^{\star,\mathrm{sup}}\mid o_t^{\mathrm{sup}},m_t^{\mathrm{sup}})\\
&+\log\pi^G(a_t^{\star,\mathrm{sup}}\mid o_t^{\mathrm{sup}},m_t^{\mathrm{sup}})\big].
\end{aligned}
\label{eq:main_anchor_supervised_loss}
\end{equation}

The denominator is the number of valid labels, not the sum of confidence weights, and the loss is zero when $\mathcal B_M$ is empty. The fused term trains conditional vehicle choice without changing the frozen flight marginal; the standalone term also trains graph flight preferences. For unanchored policies, supervision uses only their own joint distribution and no anchor KL term. All likelihoods use the mask associated with their rollout or supervised observation.

\subsection{Prioritized Replay-Augmented Training}
\label{sec:main_replay}

Replay supplements on-policy updates with transitions from terminal rollout segments, tagged by the source day's total delay. Periodically cleared intermediate segments are not retained. Transition priority combines operating-day quality and the magnitude of its local reward:

\begin{equation}
p_b=\beta p_b^E+(1-\beta)p_b^L,\qquad\beta\in[0,1],
\label{eq:main_replay_priority}
\end{equation}

Here $p_b^E$ favours low-delay days, $p_b^L$ emphasizes larger-magnitude local rewards, and $\beta$ balances them. Mixed batches draw from the best segments, worst segments, and priority sampler. Replayed actions use stored behaviour probabilities in a clipped surrogate with one-step critic targets; they receive no MIP supervision. This supplementary update does not fully remove off-policy bias. Sampling probabilities, weighting, and the replay loss are specified in \ref{app:replay_details}.

\FloatBarrier
\endgroup

\section{Case Study}
\label{sec:case_study}

This section evaluates the proposed framework through a numerical case study. Section~\ref{sec:case_parameter_setting} presents the parameter settings, Section~\ref{sec:case_experimental_setup} describes the experimental design and evaluation metrics, and Section~\ref{sec:case_results} reports the benchmark comparisons and ablation study.

\subsection{Parameter Setting}
\label{sec:case_parameter_setting}

\begin{figure}[!htbp]
\centering
\includegraphics[width=\linewidth]{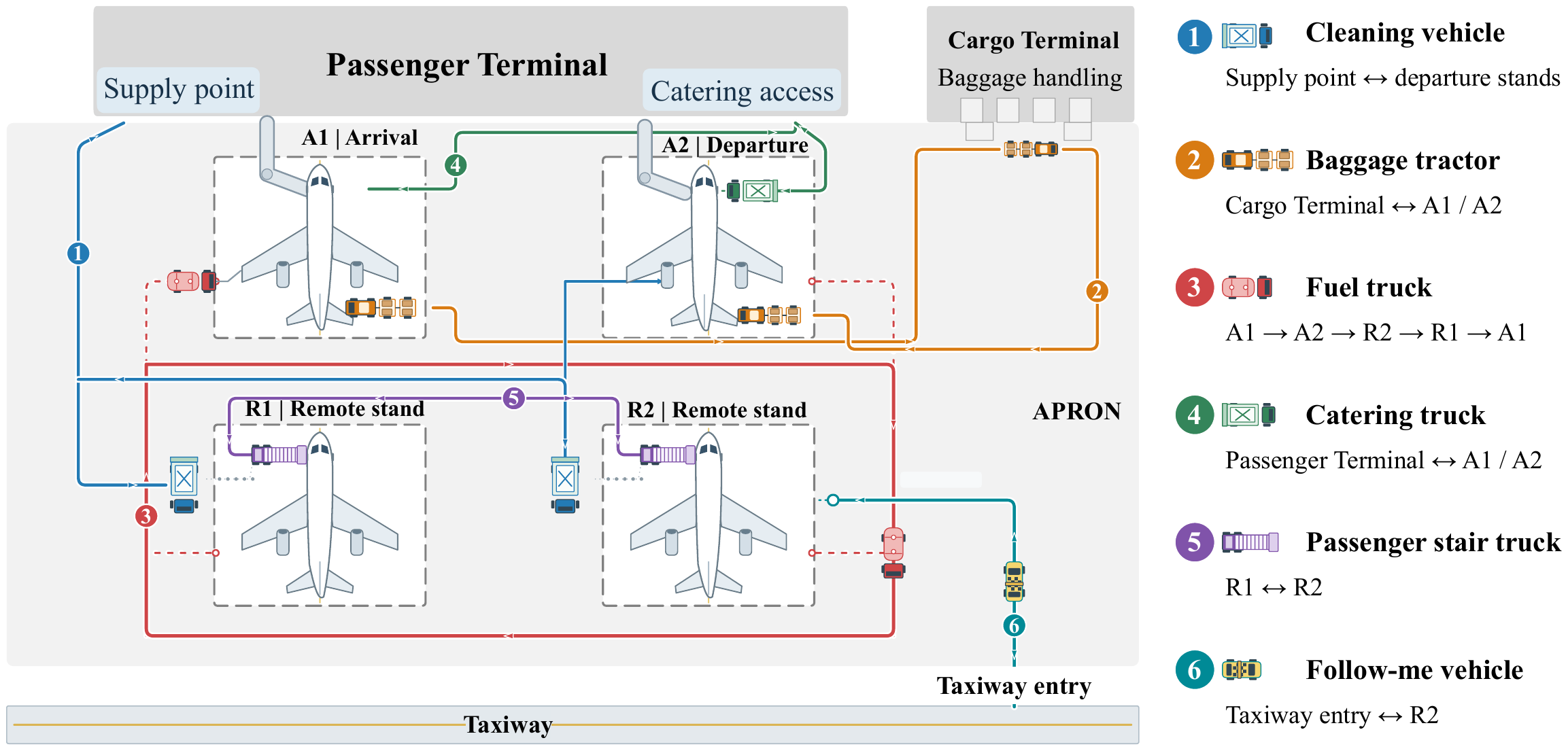}
\caption{Conceptual illustration of the service patterns of six ground service vehicle types. Numbered routes distinguish their service links to contact stands (A1 and A2), remote stands (R1 and R2), and support facilities. The layout is schematic.}
\label{fig:case_airside_dispatch}
\end{figure}

The proposed framework is evaluated through simulations using real-world data from Shanghai Pudong International Airport (PVG). The case-study sample contains 151 flights, comprising 100 departures and 51 arrivals, with 553 required service tasks. The fleet contains 34 vehicles of six ground support equipment types discussed in \citet{zhou2025review}. Table~\ref{tab:case_fleet_tasks} gives the fleet composition and service demand. Figure~\ref{fig:case_airside_dispatch} is a conceptual illustration of their service patterns.

\begin{table}[!htb]
\centering\small
\caption{Fleet composition and service demand in the PVG case-study sample.}
\label{tab:case_fleet_tasks}
\begin{tabular*}{\textwidth}{@{\extracolsep{\fill}}lrr}
\toprule
Vehicle type & Vehicles & Required services \\
\midrule
Baggage tractors & 8 & 151 \\
Cleaning vehicles & 6 & 100 \\
Catering trucks & 6 & 100 \\
Fuel trucks & 6 & 100 \\
Follow-me vehicles & 4 & 51 \\
Passenger stair trucks & 4 & 51 \\
\midrule
Total & 34 & 553 \\
\bottomrule
\end{tabular*}
\end{table}

The MLP and GAT policies use a common dispatch representation with up to 10 candidate flights. Pairing these flights with the 34 vehicles gives 340 flight--vehicle action slots before feasibility masking. The MLP receives a 589-dimensional observation, while the GAT represents flights and vehicles as nodes with assignment-specific edge features. The MLP has three shared hidden layers of 768, 384, and 192 units; the graph policy uses the bipartite architecture described in Section~\ref{sec:method_policy}.

Table~\ref{tab:case_training_parameters} summarizes the principal learning and guidance parameters. Anchored policies use a fusion gate of $\lambda_G=0.75$ and a KL stabilization coefficient of 0.01. The decision lead time is $\Omega=900$~s, and the MIP-guidance horizon is 15~min. Each guidance problem includes at most 18 look-ahead tasks.

\begin{table}[!htb]
\centering\small
\caption{Principal learning and guidance parameters.}
\label{tab:case_training_parameters}
\begin{tabular*}{\textwidth}{@{\extracolsep{\fill}}lrlr}
\toprule
Parameter & Value & Parameter & Value \\
\midrule
Discount factor $\gamma$ & 0.99 & GAE parameter $\lambda$ & 0.95 \\
PPO clipping $\epsilon_{\mathrm{PPO}}$ & 0.20 & Update epochs $K$ & 8 \\
Learning rate & $1\times10^{-5}$ & Minibatch size $B$ & 64 \\
Update interval $L_u$ & 256 & Gradient clipping & 0.5 \\
Value coefficient $c_V$ & 0.50 & Entropy coefficient $c_H$ & 0.005 \\
Fusion gate $\lambda_G$ & 0.75 & KL coefficient $c_{\mathrm{KL}}$ & 0.01 \\
Guidance horizon $H$ & 15 min & Maximum look-ahead tasks & 18 \\
Initial supervision $c_S^0$ & 0.20 & Annealing rate $\kappa$ & 0.001 \\
Risk weight $\lambda_R$ & 0.35 & Tail level $\alpha_R$ & 0.8 \\
\bottomrule
\end{tabular*}
\end{table}

All PPO configurations use the reward in Section~\ref{sec:method_learning}. Risk-aware lateness is evaluated over five reference-time scenarios with offsets of $-10$, $-5$, $0$, $+5$, and $+10$~min around the nominal reference time. Supplementary observation and learning definitions are given in \ref{app:implementation}; network specifications, reward coefficients, and replay settings are collected in \ref{app:case_parameters}.

\FloatBarrier
\subsection{Experimental setup and metrics}
\label{sec:case_experimental_setup}

The experiments compare the proposed policy with seven reduced PPO configurations to examine graph representation, anchoring, anchor provenance, and training-time guidance. Table~\ref{tab:case_model_symbols} defines the eight configurations. In the three-field notation, $\mathrm{B}$ and $\mathrm{T}$ denote training without and with MIP guidance, an overbar identifies a frozen MLP anchor, $\mathrm{G}$ denotes a trainable graph branch, and $\mathrm{N}$ denotes an absent component or refinement stage. Thus, $\mathrm{T}/\mathrm{G}/\mathrm{N}$ is an unanchored guided GAT, whereas $\overline{\mathrm{T}}/\mathrm{G}/\mathrm{T}$ combines a guided pretrained anchor with guided graph refinement.

\begin{table}[H]
\centering\small
\caption{Notation and meanings of the eight policy configurations.}
\label{tab:case_model_symbols}
\setlength{\tabcolsep}{5pt}
\renewcommand{\arraystretch}{1.10}
\begin{tabular}{@{}>{\raggedright\arraybackslash}p{0.18\textwidth}>{\raggedright\arraybackslash}p{\dimexpr0.82\textwidth-2\tabcolsep\relax}@{}}
\toprule
Model symbol & Meaning \\
\midrule
$\mathrm{B}/\mathrm{N}/\mathrm{N}$ & Unanchored MLP trained by PPO without MIP guidance; no GAT or anchor-refinement stage. \\
\addlinespace[2pt]
$\mathrm{T}/\mathrm{N}/\mathrm{N}$ & Unanchored MLP trained by PPO with MIP teacher guidance; no GAT or anchor-refinement stage. \\
\addlinespace[2pt]
$\mathrm{B}/\mathrm{G}/\mathrm{N}$ & Unanchored GAT trained by PPO without MIP guidance; no anchor-refinement stage. \\
\addlinespace[2pt]
$\mathrm{T}/\mathrm{G}/\mathrm{N}$ & Unanchored GAT trained by PPO with MIP teacher guidance; no anchor-refinement stage. \\
\addlinespace[2pt]
$\overline{\mathrm{B}}/\mathrm{G}/\mathrm{N}$ & Frozen MLP anchor pretrained without MIP guidance; trainable GAT refinement without MIP guidance. \\
\addlinespace[2pt]
$\overline{\mathrm{B}}/\mathrm{G}/\mathrm{T}$ & Frozen MLP anchor pretrained without MIP guidance; trainable GAT refinement with MIP guidance. \\
\addlinespace[2pt]
$\overline{\mathrm{T}}/\mathrm{G}/\mathrm{N}$ & Frozen MLP anchor pretrained with MIP guidance; trainable GAT refinement without MIP guidance. \\
\addlinespace[2pt]
$\overline{\mathrm{T}}/\mathrm{G}/\mathrm{T}$ & Frozen MLP anchor pretrained with MIP guidance; trainable GAT refinement with MIP guidance. \\
\bottomrule
\end{tabular}
\end{table}

Each PPO configuration is trained with seeds 0--3 for 2000 episodes per run; the budget applies separately to anchor pretraining and graph refinement. Anchors are matched by training seed. The best-delay checkpoint is updated using improvements in delay statistics recorded during training. Checkpoint selection uses training feedback only. Each selected checkpoint is then evaluated deterministically on 100 common randomized flight scenarios (seeds 42--141), each representing one operating day. These 100 test scenarios are excluded from checkpoint and hyperparameter selection. At the start of each scenario, each flight's reference time receives an independent uniform perturbation in $[-900,900]$~s and remains fixed for that operating day. Initial vehicle positions are fixed, the decision lead time is 900~s, and pre-assignment is disabled. Evaluation yields 3200 operating-day outcomes across the eight configurations. No separate checkpoint is selected for vehicle task-count CV, and deployed policies do not call the MIP expert.

The external benchmarks are DQN \citep{mnih2015human}, three dispatching rules (deadline first, nearest first, and weighted hybrid), GA-Improve \citep{luo2024digitaltwins}, and Neural-AGH \citep{wu2023neural}. The two PPO representatives are the proposed $\overline{\mathrm{T}}/\mathrm{G}/\mathrm{T}$ and the lower-CV $\mathrm{T}/\mathrm{G}/\mathrm{N}$ from the 15-min batch. All methods share the feasible-action mask, current-information restriction, and test scenarios. DQN and Neural-AGH use the same four training seeds and 2000-episode budget. Neural-AGH is trained separately with this study's objective, the negative cumulative reward, and its original objective, total fleet travel distance. GA-Improve uses four search runs per scenario. These published methods are adapted to the present dispatch environment.

For learned policies, reported means and sample standard deviations (SDs) summarize four training-seed means, each averaged over 100 scenarios. Dispatching-rule statistics summarize the 100 scenarios; GA statistics summarize 100 scenario means, each averaging four search runs. Internal contrasts pair training seeds and scenarios. These summaries describe observed variation without treating scenario evaluations as independent training repetitions or establishing statistical equivalence.

Flight completion and daily schedule margin are defined as
\begin{equation}
\begin{aligned}
\mathrm{Completion}&=100\frac{\sum_{i\in\mathcal{I}}q_i}{|\mathcal{I}|}=100\rho^{\mathrm{C}},\\
\mathrm{Margin}&=-\frac{1}{60}\sum_{i\in\mathcal{I}_T^{\mathrm{done}}}d_{i,T}
=-\frac{D^{\mathrm{tot}}}{60},
\end{aligned}
\label{eq:case_eval_completion_margin}
\end{equation}
where $q_i$ indicates completion of all required services for flight $i$, and $d_{i,T}=\max_{k\in\mathcal{K}_i^{\mathrm{R}}}(\tau_{ik}^{\mathrm{arr}}-\delta_{ik,T})$ is its signed delay relative to the terminal-epoch deadline. Larger daily schedule margin indicates a greater daily aggregate timing buffer. Because early flights can offset late flights, daily schedule margin is interpreted together with completion and tardiness.

The vehicle task-count coefficient of variation (CV) is defined as
\begin{equation}
\mathrm{CV}_n=
\begin{cases}
\displaystyle\frac{\sqrt{|\mathcal{J}|^{-1}\sum_{j\in\mathcal{J}}(n_j-\bar n)^2}}{\bar n},&\bar n>0,\\
0,&\bar n=0,
\end{cases}
\qquad \bar n=|\mathcal{J}|^{-1}\sum_{j\in\mathcal{J}}n_j,
\label{eq:case_eval_vehicle_cv}
\end{equation}
where $n_j$ is the number of completed services assigned to vehicle $j$. Lower vehicle task-count CV indicates more balanced task counts; it does not measure working-time or utilization balance. Metrics are computed per episode before aggregation. Online decision time is measured in milliseconds per dispatch, while training cost includes anchor pretraining where applicable.

\FloatBarrier

\subsection{Experimental results}
\label{sec:case_results}

The analysis first relates the external performance differences to the methods' dispatch objectives and decision structures. Day-matched comparisons then examine whether these differences persist across operating scenarios. Finally, the configuration contrasts assess how graph representation, anchor pretraining, and conditional vehicle refinement contribute to the observed timing--balance trade-off.

\subsubsection{Operating performance against external benchmarks}
\label{sec:results_external}

\begin{figure}[!htbp]
\centering
\includegraphics[width=0.9\textwidth]{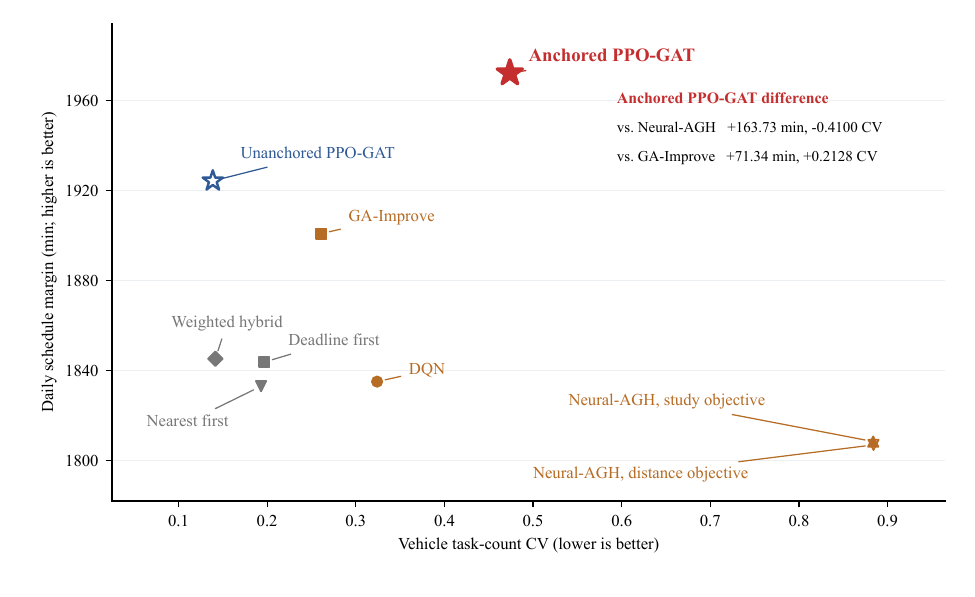}
\caption{Daily schedule margin and vehicle task-count CV across 100 common operating days. Each marker locates one method's mean vehicle task-count CV and daily schedule margin. Upper-left positions combine a larger buffer with a more even workload. The filled red star marks the proposed anchored policy, and the open blue star marks the unanchored guided GAT. Table~\ref{tab:results_external} reports the corresponding variability.}
\label{fig:operating_positions}
\end{figure}

All nine methods completed every flight on the 100 common operating days, with zero recorded positive tardiness. Consequently, the separation in Fig.~\ref{fig:operating_positions} reflects predeadline service buffer and the distribution of completed tasks. The proposed anchored PPO-GAT achieved the largest mean daily schedule margin, 1972.15~min, exceeding DQN by 137.10~min and the three dispatching rules by 126.93--139.14~min. Because daily schedule margin is determined by the least timely required service of each flight, these gains imply earlier service at the flight bottlenecks in aggregate. Improving an already early, noncritical service would leave the flight's contribution to daily schedule margin unchanged. The results therefore suggest value in coordinating the sequence of flight services as well as choosing an available nearby vehicle.

The dispatching rules illustrate why completion, timing, and workload balance require separate interpretation. Their mean daily schedule margins cluster between 1833.02 and 1845.22~min, while their vehicle task-count CV values range from 0.1415 to 0.1968. Deadline first gives preference to urgency, nearest first to current travel time, and the weighted hybrid combines normalized deadline, travel, and completed-workload scores with fixed weights. These rules can produce balanced task counts, as the weighted hybrid's low vehicle task-count CV shows, but their rankings have no learned estimate of the consequences of consuming a vehicle for later services. The PPO policies receive cumulative trajectory feedback, and guided training additionally supplies recommendations that account for near-future tasks and vehicle availability. This combination offers a plausible explanation for the larger timing buffers. The common mask removes busy or incompatible assignments for every method, so the shared 100\% completion rate alone provides little discrimination between their ranking strategies.

The two PPO variants reveal the effect of constraining the dispatch decision. The unanchored guided GAT achieved the lowest vehicle task-count CV, 0.1387, at a daily schedule margin of 1924.22~min. The anchored policy gained a further 47.93~min but had a higher vehicle task-count CV, 0.4738. In the unanchored network, a single normalization over feasible flight--vehicle pairs allows graph scores to alter both the selected flight and vehicle. In the anchored network, the frozen MLP supplies the flight marginal, and the graph branch changes vehicle preferences conditional on that flight. Thus the anchored graph cannot directly choose a different flight at the same observation to obtain a better workload allocation. Its lower freedom to alter flight priorities is consistent with the larger buffer and less even task counts. The component comparisons below assess this explanation within the PPO family. The anchored policy also includes a separate pretraining stage, so the external comparison measures the complete training pipelines.

The differences from GA-Improve also reflect the objectives being optimized. The proposed policy increased daily schedule margin by 71.34~min (3.75\%), with vehicle task-count CV increasing from 0.2610 to 0.4738. GA-Improve first prioritizes deadline feasibility, then evaluates an equally weighted combination of distance and waiting. Once all services meet their deadlines, this fitness can prefer shorter travel or less waiting without rewarding every additional minute of predeadline flight buffer. PPO training uses assignment earliness and lateness, system-transition feedback, and urgency shaping; the teacher additionally accounts for travel and completed workload. In the reported evaluations, terminal earliness utility is already saturated and vehicle task-count CV is below the terminal penalty threshold, so the terminal reward does not distinguish these outcomes. The observed differences are consistent with the combined intermediate feedback and policy structures, without isolating the contribution of any individual reward component. GA-Improve's better balance also shows that the proposed policy's timing advantage carries an operational trade-off. The unanchored GAT achieves another combination, improving GA-Improve's daily schedule margin by 23.41~min and lowering vehicle task-count CV by 46.9\%.

Against Neural-AGH trained on the dispatch objective, the proposed policy gained 163.73~min (9.05\%) and reduced vehicle task-count CV by 46.4\%. Neural-AGH's distance-trained variant produced a very similar daily schedule margin and vehicle task-count CV, 1806.94~min and 0.8841, compared with 1808.42~min and 0.8838 under the dispatch objective. Changing its training objective therefore had little effect on these two outcomes in this experiment. Its adapted route-construction policy selects an executable dispatch from the earliest legal route head, whereas PPO directly scores the currently feasible flight--vehicle assignments. PPO also receives MIP supervision during training. These differences in representation, decoding, and training can affect the use of urgent service opportunities and vehicles across the day. The comparison evaluates the combined methods and does not isolate a contribution from attention or the learning algorithm alone.

\begin{table}[htbp]
\centering\small
\caption{External comparison on 100 common scenarios. Entries give means $\pm$ sample SD. For PPO, DQN and Neural-AGH, SD is across four training-seed means. For GA-Improve it is across 100 day means (four search runs per day), and for dispatch rules across 100 days. Both PPO policies use the 15-min batch. Bold entries indicate the highest mean daily schedule margin and lowest mean vehicle task-count CV. Decision times summarize recorded executions.}
\label{tab:results_external}
\begin{tabular}{@{}lrrrr@{}}
\toprule
Method & \shortstack{Daily schedule\\margin (min)} & \shortstack{Vehicle task-count\\CV} & Completion (\%) & Decision (ms) \\
\midrule
\multicolumn{5}{l}{\textit{Learned policies: SD across four training-seed means}} \\
$\overline{\mathrm{T}}/\mathrm{G}/\mathrm{T}$ (proposed) & $\boldsymbol{1972.15 \pm 0.74}$ & $0.4738 \pm 0.0509$ & 100 & $11.44 \pm 0.70$ \\
$\mathrm{T}/\mathrm{G}/\mathrm{N}$ & $1924.22 \pm 0.22$ & $\boldsymbol{0.1387 \pm 0.0016}$ & 100 & $4.95 \pm 0.81$ \\
DQN & $1835.05 \pm 13.39$ & $0.3240 \pm 0.0179$ & 100 & $1.20 \pm 0.02$ \\
\midrule
\multicolumn{5}{l}{\textit{Existing-study methods}} \\
GA-Improve & $1900.81 \pm 9.81$ & $0.2610 \pm 0.0268$ & 100 & $842.86 \pm 54.02$ \\
Neural-AGH (this study's objective) & $1808.42 \pm 0.86$ & $0.8838 \pm 0.0004$ & 100 & $15.99 \pm 0.87$ \\
Neural-AGH (original objective) & $1806.94 \pm 0.40$ & $0.8841 \pm 0.0003$ & 100 & $15.76 \pm 0.36$ \\
\midrule
\multicolumn{5}{l}{\textit{Dispatching rules: SD across 100 scenario outcomes}} \\
Deadline first & $1843.74 \pm 9.37$ & $0.1968 \pm 0.0322$ & 100 & $0.58 \pm 0.02$ \\
Nearest first & $1833.02 \pm 12.88$ & $0.1932 \pm 0.0314$ & 100 & $1.01 \pm 0.11$ \\
Weighted hybrid & $1845.22 \pm 9.62$ & $0.1415 \pm 0.0043$ & 100 & $0.61 \pm 0.02$ \\
\bottomrule
\end{tabular}
\end{table}

Table~\ref{tab:results_external} also shows that the timing gains come with additional computational requirements. The proposed policy's recorded mean decision time was 11.44~ms, compared with 4.95~ms for the unanchored GAT. Each anchored decision evaluates both the MLP and GAT branches, which adds computation to graph inference. GA-Improve searches a population at each decision, while deployed PPO uses network inference and masking. These operations explain the different computational demands, although the recorded times do not establish hardware-controlled speedups. The proposed policy's mean recorded training time across the four seeds was 9.72~h per seed, including that seed's anchor pretraining and graph-refinement stages. Its higher vehicle task-count CV than DQN and the three rules further indicates that additional training does not improve every operational objective simultaneously.

\FloatBarrier
\subsubsection{Paired comparisons on common operating days}
\label{sec:matched_days}

\begin{figure}[!htbp]
\centering
\includegraphics[width=0.9\textwidth]{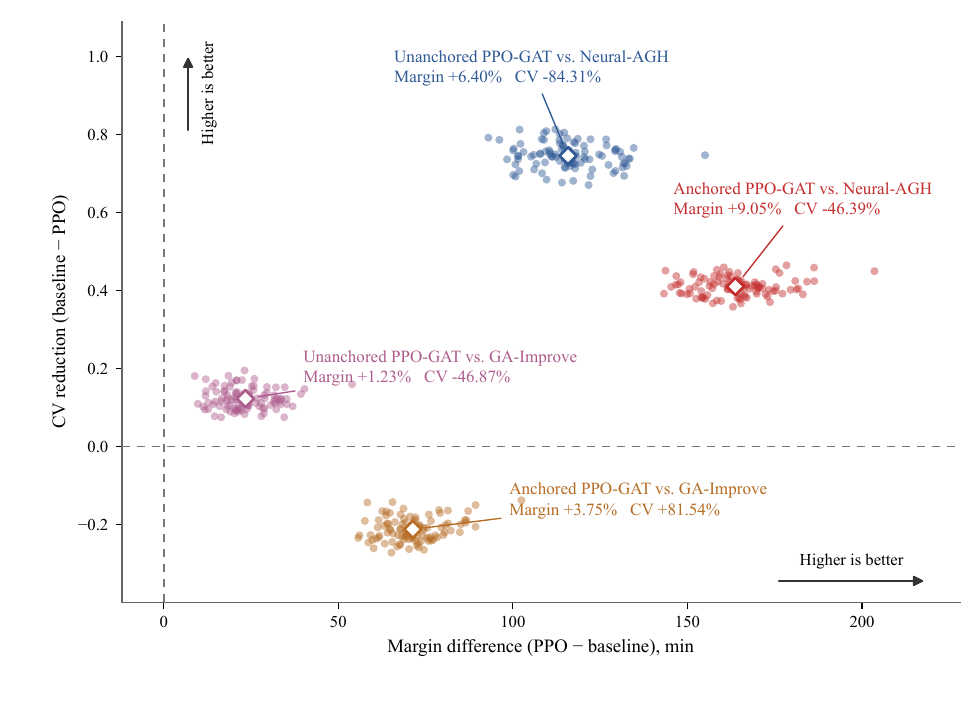}
\caption{Day-matched performance of the anchored and unanchored PPO policies against the adapted methods of \citet{wu2023neural} (study objective) and \citet{luo2024digitaltwins} (GA-Improve). Each dot is one operating day after averaging the four training seeds for each learned policy and the four search runs for GA-Improve. Four colours distinguish the policy--benchmark comparisons, and diamonds mark their means over days. Dashed lines indicate zero differences. Right of zero indicates a larger PPO daily schedule margin, and above zero indicates a lower PPO vehicle task-count CV; the upper-right quadrant therefore represents improvement in both metrics. Percentages give changes in the means over the 100 days relative to the corresponding baseline, calculated as 100 times (PPO mean divided by baseline mean minus one). Positive vehicle task-count CV percentages indicate a less even workload.}
\label{fig:matched_days}
\end{figure}

Figure~\ref{fig:matched_days} tests whether the external mean differences are driven by a few operating days. Each point compares methods under the same flight scenario after averaging the four trained policies, or the four GA search runs, within that day. Both PPO variants improve daily schedule margin and vehicle task-count CV relative to Neural-AGH on all 100 days. For the anchored policy, daily schedule margin gains range from 143.28 to 203.55~min and absolute vehicle task-count CV reductions from 0.358 to 0.464. The consistent signs across the day-matched contrasts show that the advantage in Table~\ref{tab:results_external} is distributed throughout the tested scenario set. Its magnitude still varies with the day's service sequence and resource competition.

The comparison with GA-Improve exposes the cost of the anchored policy's extra buffer. Its daily schedule margin is higher on every day, by 55.70--102.46~min, but its vehicle task-count CV is also higher on every day, by 0.138--0.273. The aggregate changes are $+3.75\%$ in daily schedule margin and $+81.54\%$ in vehicle task-count CV. By contrast, the unanchored GAT improves both measures on all 100 days, with daily schedule margin gains of 8.88--53.95~min and vehicle task-count CV reductions of 0.075--0.195. Thus the different locations of the anchored and unanchored point clouds represent persistent timing--balance choices under these scenarios.

This pattern is consistent with the anchored decision structure. Once the flight is selected through $p^M$, refinement can redistribute its service among feasible vehicles, but it cannot directly advance a different flight to exploit an underused vehicle. The unanchored policy has that additional option. However, the graph's earlier vehicle choices also change subsequent locations, availability, and masks, so preserving the flight marginal at one observation does not preserve the full-day flight sequence. The 100 comparisons share trained policies and quantify variation across operating days, rather than 100 independent training replications. Their consistent signs support the observed operating pattern under the tested flight-time noise, without demonstrating performance under more severe disruptions.

\FloatBarrier
\subsubsection{Effects of graph representation and anchor pretraining}
\label{sec:results_components}
\label{sec:results_performance}

\begin{figure}[!htbp]
\centering
\includegraphics[width=\textwidth]{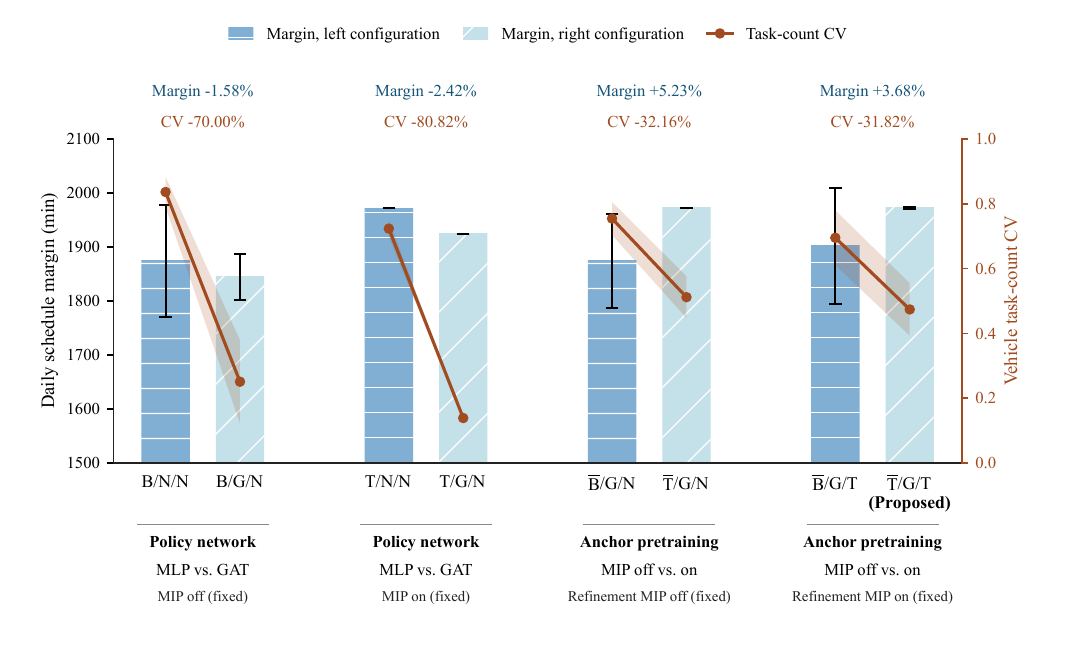}
\caption{Effects of graph representation and anchor pretraining in the 15-min batch. From left to right, the four pairs compare MLP versus GAT with MIP guidance off, MLP versus GAT with guidance on, unguided versus guided anchor pretraining with refinement guidance off, and unguided versus guided anchor pretraining with refinement guidance on. Blue bars with horizontal hatching represent the left configuration in each pair; pale-blue bars with diagonal hatching represent the right configuration. Bars show mean daily schedule margin on the left axis (1500--2100~min), with black error bars. Orange lines show mean vehicle task-count CV on the right axis, with shaded confidence bands. Lines and bands connect only within pairs. Error bars and bands indicate two-sided 95\% Student-$t$ confidence intervals across four training-seed means (three degrees of freedom), each averaged over the same 100 operating days. Percentages above each pair give $100(\mu_{\mathrm{right}}/\mu_{\mathrm{left}}-1)$ for each metric. The proposed policy is the rightmost configuration.}
\label{fig:anchor_contribution}
\end{figure}

Figure~\ref{fig:anchor_contribution} examines four configuration pairs in the 15-min batch. Without MIP guidance, replacing the standalone MLP with a GAT reduced mean vehicle task-count CV by 70.00\%, while mean daily schedule margin decreased by 1.58\% (29.64~min). With guidance, vehicle task-count CV fell by 80.82\%, while daily schedule margin decreased by 2.42\% (47.69~min). The decrease in daily schedule margin from the guided MLP to the guided GAT occurred in every matched seed, ranging from 47.10 to 48.03~min. The repeated direction under both guidance settings shows that the lower vehicle task-count CV of a standalone graph policy accompanies a change in flight-level timing priorities.

The graph provides an explicit representation of the allocation choices behind this pattern. Vehicle nodes include completed workload, and feasible edges carry travel and availability information. Message passing lets an assignment score depend on competing flights and vehicles. This structure can help the network select less-used resources when several assignments are feasible. In a standalone GAT, however, these scores are normalized jointly across flights and vehicles. A change that favours a better-balanced vehicle assignment can therefore change which flight is served next. Since each flight's contribution to daily schedule margin depends on its least timely service, the resulting service sequence can improve task-count balance while reducing buffer. The experiment changes the policy representation and scoring structure together, so it supports this interpretation of the joint policy rather than an isolated causal effect of attention.

With refinement guidance off, changing from a PPO-only anchor to a guided anchor increased daily schedule margin by 98.10~min (5.23\%) and reduced vehicle task-count CV by 32.16\%. With refinement guidance on, the corresponding changes were $+70.07$~min (3.68\%) and $-31.82\%$ in vehicle task-count CV. Both measures improved in all four matched seed pairs. The SD of daily schedule margin across training-seed means fell from 54.29 to 0.57~min for unguided refinement and from 67.61 to 0.74~min for guided refinement. These differences indicate that anchor provenance affects both the achieved operating level and its consistency across trained policies.

MIP-guided pretraining offers a specific mechanism for this effect. The teacher matches visible and near-future service tasks with compatible vehicles, charging for predicted lateness, travel, and workload while discouraging deferral of urgent services. The MLP thus receives local assignment supervision in addition to the delayed operating-day reward. During subsequent refinement its flight probabilities are frozen, so a strong priority policy remains available throughout graph training. The same restriction limits recovery from a poor anchor, because graph updates cannot directly replace its flight probabilities. The PPO-only-anchor configurations' larger between-seed variation is consistent with inheriting different initial priority policies. Guidance also changes the anchor's vehicle logits used in fusion, so the pretraining contrasts include inherited assignment preferences as well as flight priorities.

Relative to its own guided MLP anchor, the complete policy reduced vehicle task-count CV from 0.7232 to 0.4738 (34.5\%), with a mean change in daily schedule margin of only $+0.24$~min. All four seed pairs improved in vehicle task-count CV, while their changes in daily schedule margin ranged from $-0.88$ to $+0.90$~min. The factorization in \eqref{eq:main_anchor_fusion} explains how conditional vehicle refinement can produce this combination. For a fixed observation and mask, graph updates alter $q^H$ while retaining $p^M$, allowing workload redistribution among vehicles available to the chosen flight. The near-equal daily schedule margin means remain an empirical finding, because vehicle choices affect later states and the standalone MLP uses joint-action decoding. A freezing-specific effect would require an otherwise matched unfrozen-anchor control.

Additional guidance during refinement has a smaller timing effect once a guided anchor is available. Moving from $\overline{\mathrm{T}}/\mathrm{G}/\mathrm{N}$ to the proposed $\overline{\mathrm{T}}/\mathrm{G}/\mathrm{T}$ changed mean daily schedule margin by 0.02~min and reduced vehicle task-count CV from 0.5116 to 0.4738 (7.4\%). Vehicle task-count CV improved in every seed pair. The fused supervised loss can influence conditional vehicle scores while its flight marginal remains fixed, providing a route for additional allocation improvements with little observed change in timing. This contrasts with the 79.74~min daily schedule margin gain from adding guidance to a standalone GAT, where supervision can also alter flight selection. All configurations use the same risk-sensitive reward, so the comparisons identify policy and guidance effects under that reward without separately measuring the risk term's contribution.

\FloatBarrier

\section{Conclusion}
\label{sec:conclusion}

We developed a reinforcement learning framework for online dispatching of heterogeneous airport ground service vehicles under randomized flight timing. A frozen MLP anchor supplies flight-choice probabilities, and a bipartite GAT refines vehicle selection conditional on each candidate flight under a common feasibility mask. Bounded rolling-horizon MIP recommendations and scenario-based delay-risk feedback support PPO training. The construction preserves the anchor's flight probability distribution at a given state, although vehicle choices and subsequent trajectories can change. The deployed policy acts without the MIP expert.

In the case study, conditional vehicle refinement improved task-count balance while retaining a daily schedule margin close to the learned anchor's. All evaluated configurations completed all required flight services on the tested scenarios. The fully guided anchored policy maintained a daily schedule margin of approximately 1972 min and reduced vehicle task-count CV relative to its guided MLP anchor by 34.5\%. Guided anchors produced high daily schedule margins more consistently across training seeds. Refinement did not fully remove the differences inherited from PPO-only anchors.

The fully guided anchored policy achieved the highest mean daily schedule margin in the external comparison. \textcolor{black}{It exceeded the adapted genetic algorithm of \cite{luo2024digitaltwins} by 3.75\% and the adapted Neural-AGH of \citet{wu2023neural} by 9.05\% in mean daily schedule margin while dispatching in about 11 ms, though the genetic algorithm produced more balanced task counts.} The unanchored guided GAT, $\mathrm{T}/\mathrm{G}/\mathrm{N}$, offered a smaller buffer with more balanced task counts. It increased mean daily schedule margin by \textcolor{black}{4.86\%} and reduced mean vehicle task-count CV by \textcolor{black}{57.2\%} relative to DQN, and improved both means over \textcolor{black}{every external baseline}. These are aggregate advantages, and neither policy is guaranteed to dominate in every scenario. Both avoid deployment-time optimization; choosing between them depends on the priority given to timing buffer and task-count balance.

These findings apply to the simulated airport, fleet configuration, and disturbance conditions tested here. The value of additional predeadline buffer during severe disruption remains untested. Future work should assess transfer across airports, demand patterns, and fleet sizes, as well as stronger schedule perturbations, within-day reference-time revisions, and vehicle failures. Balance objectives should account for service duration and travel requirements because completed-task counts do not fully describe workload or utilization. Separate ablations of anchor freezing and risk feedback would clarify their contributions. These tests would help determine when conditional vehicle refinement remains effective as operating requirements change.

\section{Author Statement}
The authors confirm contribution to the paper as follows: study conception: X. Lao, B. Mo, Y. Shen; experiments design: X. Lao, B. Mo, Z. Zhang, Y. Shen; data collection: X. Lao, Y. Shen; analysis and interpretation of results: X. Lao, B. Mo, Y. Shen; draft manuscript preparation: X. Lao, B. Mo, Y. Shen. All authors reviewed the results and approved the final version of the manuscript.

\section{Acknowledgements}
This work is supported by the National Natural Science Foundation of China under Grant No. 52572359.

\appendix
\section{Notation}
\label{app:notation}

Table~\ref{tab:notation} summarizes the core notation used throughout the paper.

\setcounter{table}{0}
\renewcommand{\thetable}{A.\arabic{table}}
\renewcommand{\theHtable}{A.\arabic{table}}
\begingroup
\small
\begin{singlespace}
\setlength{\tabcolsep}{4pt}
\renewcommand{\arraystretch}{1.08}
\setlength{\LTleft}{0pt}
\setlength{\LTright}{0pt}
\setlength{\LTcapwidth}{\textwidth}
\begin{longtable}{@{}>{\raggedright\arraybackslash}p{0.12\textwidth}>{\raggedright\arraybackslash}p{0.35\textwidth}>{\raggedright\arraybackslash}p{0.12\textwidth}>{\raggedright\arraybackslash}p{0.35\textwidth}@{}}
\multicolumn{4}{c}{\tablename~\thetable: Core notation used in the dispatching framework\label{tab:notation}}\\[6pt]
\toprule
Notation & Meaning & Notation & Meaning \\
\midrule
\endfirsthead
\multicolumn{4}{@{}l}{\tablename\ \thetable\ (continued)}\\
\toprule
Notation & Meaning & Notation & Meaning \\
\midrule
\endhead
\midrule
\multicolumn{4}{r@{}}{Continued on next page}\\
\endfoot
\bottomrule
\endlastfoot

\multicolumn{4}{@{}l}{\textit{Scheduling sets and time}}\\
$\mathcal{I}$ & set of flights & $\mathcal{J}$ & set of ground service vehicles \\
$\mathcal{K}$ & set of service types & \textcolor{black}{$\mathcal{K}_i^{\mathrm{R}}$} & \textcolor{black}{services requested by flight $i$} \\
\textcolor{black}{$\mathcal{K}_j^{\mathrm{V}}$} & \textcolor{black}{service types supplied by vehicle $j$} & $t$ & decision-epoch index \\
$\tau_t$ & physical time at epoch $t$ & $(i,k)$ & service task for flight $i$ and service type $k$ \\
\textcolor{black}{$\bar{\xi}_{i,t}$} & \textcolor{black}{nominal flight reference time} & $\Delta_k$ & required lead time for service type $k$ \\
$\Omega_k$ & dispatch look-ahead time for service type $k$ & $\delta_{ik,t}$ & service-task deadline \\
$\varrho_{ik,t}$ & teacher service look-ahead boundary & $\mathcal{R}_t$ & released, unassigned task set \\
$\mathcal{I}_t^{\mathrm{C}}$ & ordered candidate flights & $\mathcal{J}_t^0$ & idle vehicle set \\
$\chi_{ijk}$ & task--vehicle compatibility indicator & $\mathcal{P}_t$ & unfinished, unassigned requirements \\
$\varrho_{i,t}$ & flight-level release time & $\delta^{\mathrm{flt}}_{i,t}$ & minimum over all required deadlines \\
$\mathcal{I}_t^{\mathrm{done}}$ & fully completed flights & $\varkappa(i,j,S_t)$ & service selected from flight and vehicle \\
$\mathcal{A}(S_t)$ & physically feasible flight--vehicle actions &  &  \\

\addlinespace[3pt]
\multicolumn{4}{@{}l}{\textit{State and graph policy}}\\
$S_t$ & complete simulator state & $a_t=(i,j)$ & flight--vehicle policy action \\
$g_t$ & system-level feature vector & \textcolor{black}{$x^{\mathrm{F}}_{i,t}$} & candidate-flight feature vector \\
\textcolor{black}{$x^{\mathrm{V}}_{j,t}$} & vehicle-status feature vector & \textcolor{black}{$\mathcal{A}^{\mathrm{C}}(S_t)$} & \textcolor{black}{feasible candidate action set} \\
$\mathcal{G}_t$ & bipartite candidate dispatch graph & $\mathcal{E}_t$ & feasible graph-edge set \\
$e_{ij,t}$ & flight--vehicle edge features & $\hat d_{ijk,t}$ & predicted assignment lateness \\
$\pi_\Theta$ & masked dispatch policy & $V_\phi$ & critic value function \\
$p^M$ & flight probability distribution & $q^H$ & conditional vehicle distribution \\
$\pi^M$ & frozen MLP action distribution & $\pi^G$ & standalone GAT action distribution \\
$\pi^H$ & joint policy of the anchored model & $\lambda_G$ & logit-fusion gate \\
$z^M$ & base MLP assignment logits & $\widetilde z^G$ & standardized GAT residual logits \\
$N_C$ & maximum number of candidate-flight slots & $N_V$ & maximum number of vehicle slots \\
$o_t$ & truncated policy observation & $m_{ij,t}$ & feasible-action edge mask \\
$o_t^{\mathrm{sup}}$ & expert-augmented observation & $m_t^{\mathrm{sup}}$ & expert-augmented mask \\
$\Theta$ & trainable encoder, actor, critic parameters &  &  \\

\addlinespace[3pt]
\multicolumn{4}{@{}l}{\textit{Reward and risk}}\\
\textcolor{black}{$r_t^{\mathrm{A}}$} & assignment-level reward & \textcolor{black}{$r_t^{\mathrm{S}}$} & system-level shaping reward \\
\textcolor{black}{$r_T^{\mathrm{E}}$} & terminal episode reward & $\omega_k$ & service-priority weight \\
$f_E$ & early-arrival bonus function & $f_L$ & lateness-penalty function \\
$\alpha_E$ & early-arrival bonus scale & $\bar e$ & early-arrival bonus cap \\
$\sigma_E$ & early-arrival time scale & $\alpha_L$ & lateness-penalty scale \\
$\bar l$ & lateness-penalty cap & $\sigma_L$ & lateness-penalty time scale \\
\textcolor{black}{$\alpha_\Delta$} & \textcolor{black}{delay-change scale} & \textcolor{black}{$\sigma_\Delta$} & \textcolor{black}{delay-change time scale} \\
\textcolor{black}{$\alpha_P$} & \textcolor{black}{positive-delay pressure scale} & \textcolor{black}{$\alpha_N$} & \textcolor{black}{negative-delay bonus scale} \\
\textcolor{black}{$\sigma_P$} & \textcolor{black}{positive-delay pressure time scale} & \textcolor{black}{$\sigma_N$} & \textcolor{black}{negative-delay bonus time scale} \\
\textcolor{black}{$\eta$} & \textcolor{black}{urgency-shaping weight} & \textcolor{black}{$U$} & \textcolor{black}{system urgency score} \\
$D_t$ & cumulative realized delay & $D^{\mathrm{tot}}$ & total realized delay \\
$\zeta$ & risk-aversion weight & $\alpha_R$ & upper-tail indexing parameter \\
$\lambda_R$ & risk-lateness blending weight & \textcolor{black}{$\rho^{\mathrm{C}}$} & \textcolor{black}{flight-completion ratio} \\
$\mathrm{CV}_d$ & flight-delay dispersion & $\mathrm{CV}_n$ & vehicle task-count CV \\
\textcolor{black}{$\mathcal H_{\kappa,t}$} & \textcolor{black}{vehicle-type stockout charge} & $d^{\mathrm{eff}}_{ijk,t}$ & nonnegative risk-adjusted lateness \\
$\hat d^{\mathrm{MIP}}_{ijk,t}$ & signed MIP lateness & $\lambda_{\mathrm{comp}}$ & incompletion penalty coefficient \\
$\lambda_{\mathrm{tr}}$ & MIP travel-cost weight & $\widehat r_t^{\mathrm{A}},\widehat r_t^{\mathrm{S}}$ & raw reward components \\
$p_{\mathrm{to}}$ & incomplete-timeout penalty &  &  \\

\addlinespace[3pt]
\multicolumn{4}{@{}l}{\textit{MIP, PPO, and replay}}\\
$H$ & rolling look-ahead horizon & $\mathcal{R}_t^H$ & truncated teacher task set \\
$\mathcal{J}_t^H$ & horizon vehicle set & $x_{ijk}$ & binary assignment variable \\
$u_{ik}$ & unmatched-task indicator & $C_{ijk,t}$ & predicted dispatch cost \\
$P_{ik,t}$ & unmatched-task penalty & $a_t^{\star,\mathrm{sup}}$ & recoded expert action label \\
$w_t^{\mathrm{MIP}}$ & expert confidence weight & $\gamma$ & discount factor \\
$\lambda$ & GAE parameter & $\epsilon_{\mathrm{PPO}}$ & PPO clipping coefficient \\
$c_V$ & value-loss coefficient & $c_H$ & entropy coefficient \\
$c_S^0$ & initial MIP-guidance weight & $\kappa$ & MIP-guidance decay rate \\
$L_u$ & rollout segment length & $K$ & PPO epochs per update \\
$B$ & mini-batch size & $\mathcal{D}$ & replay buffer \\
$p_b$ & raw combined priority score & $p_b^E$ & episode-quality priority \\
$p_b^L$ & local-learning-signal priority & $\beta$ & replay-priority mixture weight \\
$\alpha$ & local-priority scaling exponent & $K_H$ & teacher task cap \\
$P_b$ & normalized priority-branch probability & $\alpha_{\mathrm{samp}}$ & priority sampling exponent \\
$\mu_b$ & stored sample's behavior policy & $A_b^{\mathrm{rep}}$ & detached one-step replay advantage \\
\end{longtable}
\end{singlespace}
\endgroup

\section{Supplementary method details}
\label{app:implementation}
\setcounter{equation}{0}
\renewcommand{\theequation}{B.\arabic{equation}}
\renewcommand{\theHequation}{B.\arabic{equation}}

This appendix supplements Section~\ref{sec:method} with policy-feasibility conventions, reward functions, teacher-label construction, and learning definitions. Key numerical settings are collected in \ref{app:case_parameters}.

\FloatBarrier
\subsection{Policy representation and feasibility}
\label{app:graph_details}
\label{app:dispatch_details}

\paragraph{Release and service selection}
The flight-release boundary in \eqref{eq:main_release_time} uses the earliest deadline over all required services, including those already assigned or completed. Releasing a flight makes its unassigned requirements available to the policy; an individual requirement need not yet satisfy its own service-level release boundary. The teacher checks this additional boundary separately. Once assigned, a service leaves $\mathcal P_t$ even while travel or service continues. For a selected flight--vehicle pair, $\varkappa(i,j,S_t)$ chooses the unassigned compatible service with the smallest priority level, breaking ties in a fixed order. The action mask restricts dispatch to idle, compatible vehicles at valid locations. If no candidate assignment is feasible, the simulator advances time automatically.

\paragraph{Observation and graph}
Candidate flights are ordered by earliest required-service deadline, then by decreasing unassigned-service count, and capped at $N_C$. Each node represents a flight with potentially several pending services. Flight features describe deadline slack, pending and completed services, arrival/departure status, stand, and reference time. Vehicle features describe operating status, location, queued assignments, completed tasks, and next availability. Global features summarize time, completion, signed delay, pending demand, and fleet availability. They do not expose the teacher's full future schedule.

Each edge carries compatibility, flight slack, vehicle-availability gap, travel time, a nonnegative lateness proxy, and completed vehicle workload. The proxy is $[b_{j,t}-\tau_t+c(n_{j,t},\ell_i,\tau_t)-(\delta^{\mathrm{flt}}_{i,t}-\tau_t)]_+$; it omits service release and duration and differs from the service-specific signed lateness used in the reward. Features are normalized before encoding. All real vehicles, including busy ones, contribute to pooled context, while only feasible edges participate in message passing and action selection.

\paragraph{Graph encoding}
Linear projections initialize node embeddings, $h_{i,t}^{\mathrm F,0}=W_Fx_{i,t}^{\mathrm F}$ and $h_{j,t}^{\mathrm V,0}=W_Vx_{j,t}^{\mathrm V}$. At layer $\ell$, the flight-side update is
\begin{equation}
\begin{aligned}
m_{j\to i,t}^{\ell}&=W_M^\ell[h_{j,t}^{\mathrm V,\ell};e_{ij,t}],\\
a_{i,j,t}^{\ell}&=\operatorname{softmax}_{j:(i,j)\in\mathcal E_t}
\psi_\ell(h_{i,t}^{\mathrm F,\ell},h_{j,t}^{\mathrm V,\ell},e_{ij,t},g_t),\\
h_{i,t}^{\mathrm F,\ell+1}&=\sigma\!\left(W_S^\ell h_{i,t}^{\mathrm F,\ell}
+\sum_{j:(i,j)\in\mathcal E_t}a_{i,j,t}^{\ell}m_{j\to i,t}^{\ell}\right).
\end{aligned}
\label{eq:main_gat_task_update}
\end{equation}
Here brackets denote concatenation, $\psi_\ell$ is a learned attention score, and $\sigma$ is a nonlinear activation. A symmetric update produces vehicle embeddings. After $L_G$ layers, global encoding and mean node embeddings form the graph context:
\begin{equation}
h_t^G=f_\omega^{\mathrm{pool}}\!\left[
f_\omega^{\mathrm{global}}(g_t);
\operatorname{mean}_{i\in\mathcal I_t^{\mathrm C}}h_{i,t}^{\mathrm F};
\operatorname{mean}_{j\in\mathcal J_t^{\mathrm C}}h_{j,t}^{\mathrm V}\right].
\label{eq:main_gat}
\end{equation}
Pooling excludes padded nodes. The actor and critic use this context as in \eqref{eq:main_actor_critic}.

\paragraph{Graph-correction scale}
For $N_t=|\mathcal A^{\mathrm C}(S_t)|>0$, the graph logits in the anchored policy are standardized over feasible actions:
\begin{equation}
\begin{aligned}
\widetilde z^G_{ij,t}&=\frac{z^G_{ij,t}-\mu_{G,t}}{\sqrt{v_{G,t}+\epsilon_z}},\\
\mu_{G,t}&=\frac{1}{N_t}\sum_{(i,j)\in\mathcal A^{\mathrm C}(S_t)}z^G_{ij,t},\qquad
v_{G,t}=\frac{1}{N_t}\sum_{(i,j)\in\mathcal A^{\mathrm C}(S_t)}(z^G_{ij,t}-\mu_{G,t})^2.
\end{aligned}
\label{eq:main_logit_standardization}
\end{equation}
The constant $\epsilon_z>0$ ensures numerical stability. At $\lambda_G=0$, the joint distribution equals the anchor's, but two-stage deterministic decoding can differ from its joint-action argmax. Flight-marginal preservation at a fixed state therefore does not imply identical operating-day trajectories.

\subsection{Supplementary reward definitions}
\label{app:reward_details}

\paragraph{Assignment quality and risk}
For nonnegative arguments, the bounded functions in \eqref{eq:main_assignment_reward} are
\begin{equation}
f_E(x)=\alpha_E\min\{\bar e,x/\sigma_E\},\qquad
f_L(x)=\alpha_L\min\{\bar l,x/\sigma_L\}.
\label{eq:main_reward_early_late}
\end{equation}
The amplitudes and caps are nonnegative and the time scales are positive. Scenario deadlines are $\delta_{ik,t}^{(m)}=\xi_{i,t}^{(m)}-\Delta_k$, giving lateness $\hat d_{ijk,t}^{(m)}=\tau_t+c(n_{j,t},\ell_i,\tau_t)-\delta_{ik,t}^{(m)}$. Order the positive-part values as $s_{(1)}\le\cdots\le s_{(M)}$. With $k_{\alpha_R}=\lfloor\alpha_R(M-1)\rfloor$, the finite-scenario upper-tail mean in \eqref{eq:main_risk_lateness} is
\begin{equation}
\operatorname{UTM}_{\alpha_R}
\left(\{[\hat d_{ijk,t}^{(m)}]_+\}_{m=1}^{M}\right)
=\frac{1}{M-k_{\alpha_R}}\sum_{m=k_{\alpha_R}+1}^{M}s_{(m)}.
\label{eq:appB_empirical_cvar}
\end{equation}
For $M=5$ and $\alpha_R=0.8$, this averages the two largest values; it need not equal standard $\mathrm{CVaR}_{\alpha_R}$.

\paragraph{Scarce-vehicle protection}
Let $r_{\kappa,t}$ be the number of idle type-$\kappa$ vehicles remaining after dispatch. The stockout charge uses
\begin{equation}
\mathcal H_{\kappa,t}
=\mathbbm{1}\{r_{\kappa,t}=0\}\min\{Q_{\kappa,t},\bar Q\}
+\tfrac12\mathbbm{1}\{r_{\kappa,t}=1\}\min\{Q_{\kappa,t},\bar Q/2\},
\label{eq:appB_stockout_hedge}
\end{equation}
where, for the current service $(i,k)$,
\begin{equation}
Q_{\kappa,t}=\left|\left\{(h,l)\in\mathcal P_t\setminus\{(i,k)\}:
\operatorname{type}(l)=\kappa,\ \delta_{hl,t}>\tau_t,\
\delta_{hl,t}-\Omega\le\tau_t+1800\right\}\right|.
\label{eq:appB_future_demand}
\end{equation}
This counts unassigned same-type services with future deadlines whose release boundary falls within 1800~s, including already released services. The charge vanishes if at least two vehicles remain idle. This 1800~s demand window differs from the teacher's 900~s guidance horizon.

\paragraph{System feedback and terminal utility}
The component functions in \eqref{eq:main_system_reward} are
\begin{equation}
\begin{aligned}
F_\Delta(D_{t+1}-D_t)&=-\alpha_\Delta\tanh\!\left((D_{t+1}-D_t)/\sigma_\Delta\right),\\
F_P(D)&=-\alpha_P[D]_+/\sigma_P+\alpha_N\min\{1,[-D]_+/\sigma_N\}.
\end{aligned}
\label{eq:main_delay_change_reward}
\end{equation}
The change in recorded delay includes newly completed flights. Reference times and service deadlines remain fixed within each evaluation scenario. The urgency score is
\begin{equation}
U(S_t)=\beta_0|\mathcal I_t^{\mathrm{pend}}|+\beta_1[D_t]_+
+\sum_{i\in\hat{\mathcal I}_t}n_{i,t}^{\mathrm{pend}}\,
\varphi(\delta^{\mathrm{flt}}_{i,t}-\tau_t),
\label{eq:main_urgency_potential}
\end{equation}
where $\mathcal I_t^{\mathrm{pend}}$ contains flights with unfinished services, $n_{i,t}^{\mathrm{pend}}$ counts unassigned services, and $\hat{\mathcal I}_t$ contains the five most urgent candidates. With $\beta_0=0.1$ and $\beta_1=1/(4\Omega)$, the kernel is $\varphi(x)=2$ for $0<x<2\Omega$, $1$ for $2\Omega\le x<4\Omega$, and zero otherwise. Nonpositive slack gives no anticipatory contribution through this kernel; unfinished-work and delay terms remain active.

The terminal coefficients in \eqref{eq:main_terminal_reward} are $\lambda_{\mathrm{comp}}=500$, $\lambda_d=100$, $\bar c_d=0.5$, $\lambda_n=20$, and $\bar c_n=1.2$. The delay utility is
\begin{equation}
F_D(D)=2000+500\min\!\left\{1,\frac{[-D]_+}{8\Omega}\right\}
-\frac12\min\{[D]_+,2\Omega\}-\frac13[D-2\Omega]_+.
\label{eq:case_terminal_delay_utility}
\end{equation}
It rewards aggregate earliness up to $8\Omega$ and penalizes positive delay more steeply over the first $2\Omega$. With full completion, $D\le-8\Omega$, zero delay-dispersion penalty, and vehicle task-count CV at or below $\bar c_n$, the terminal reward equals 2500. Intermediate assignment and system rewards still depend on the dispatch trajectory. The delay-dispersion coefficient is the standard deviation divided by the mean completed-flight delay when that mean is positive, and zero otherwise. Vehicle task-count CV follows \eqref{eq:case_eval_vehicle_cv}; dispersion statistics and completed-flight sums are zero for empty sets.

Before summation, the assignment reward is clipped to $[-5,5]$, and the pressure and urgency terms are each clipped to $[-1,1]$. The terminal term is appended only to the last transition. Neither the resulting sum nor terminal utility is clipped afterward; incomplete service at timeout incurs the additional penalty $-20$.

\subsection{Rolling-horizon teacher}
\label{app:teacher_details}

The teacher considers unassigned services with $\varrho_{ik,t}\le\tau_t+H$, ordered by increasing deadline and priority level. It retains at most $K_H=18$ tasks:
\begin{equation}
\mathcal R_t^H=\operatorname{Top}_{K_H}^{\mathrm{lex}}
\left(\{(i,k)\in\mathcal P_t:\varrho_{ik,t}\le\tau_t+H\};\ \delta_{ik,t},p_k\right).
\label{eq:main_horizon_tasks}
\end{equation}
Eligible vehicles have valid locations and become available by $\tau_t+H$. The teacher uses service-level release boundaries, so its task set need not contain every service feasible under the policy's flight-level release. Predicted service start and lateness are
\begin{equation}
\tilde a_{ijk,t}=\max\{\tau_t,b_{j,t},\varrho_{ik,t}\}+c(n_{j,t},\ell_i,\tau_t),
\qquad \hat d^{\mathrm{MIP}}_{ijk,t}=\tilde a_{ijk,t}-\delta_{ik,t}.
\label{eq:appB_mip_times}
\end{equation}
Travel is approximated from the recorded vehicle node, including for busy vehicles. The matching cost and deferral penalty in \eqref{eq:main_mip} are
\begin{equation}
\begin{aligned}
C_{ijk,t}={}&\lambda_L\frac{[\hat d^{\mathrm{MIP}}_{ijk,t}]_+}{2\Omega/3}
-\lambda_E\min\!\left\{\frac{[-\hat d^{\mathrm{MIP}}_{ijk,t}]_+}{4\Omega},2\right\}\\
&+\lambda_{\mathrm{tr}}\frac{c(n_{j,t},\ell_i,\tau_t)}{\Omega}
+\lambda_W\frac{w_{j,t}}{20}-\lambda_P\omega_k,\\
P_{ik,t}={}&\lambda_U\left(1+\frac{\bar s}{\epsilon_M+[\delta_{ik,t}-\tau_t]_+}\right)\omega_k.
\end{aligned}
\label{eq:appB_mip_cost}
\end{equation}
Here $w_{j,t}$ is completed vehicle workload, $\bar s=2\Omega/3$, and $\epsilon_M>0$ bounds the deferral penalty near zero slack.

Recommendations become labels only if the service and flight are released, the service is unassigned, the vehicle is idle and compatible at a valid location, and $k=\varkappa(i,j,S_t)$. Pairs already represented in the candidate list must also pass its action mask. Among accepted pairs, the lowest local cost supplies the label, and the gap between the two lowest local costs determines confidence through \eqref{eq:main_mip_weight}. A single accepted pair receives confidence one; no accepted pair gives no supervision. This gap does not compare globally distinct matching solutions.

If the selected flight is outside the candidate list, it is added within the same capacity, replacing the least urgent candidate when necessary. The supervised observation and feasibility mask are rebuilt, and any label failing that mask is discarded. This changes the supervised representation while preserving the physical state and service mapping; rollout observations and masks remain as collected.

\newpage
\subsection{Learning and replay}
\label{app:ppo_details}

\paragraph{On-policy update}
We use the clipped PPO surrogate with generalized advantage estimation \citep{schulman2017ppo,schulman2015gae}. With terminal indicator $d_t$, the residual and advantage satisfy
\begin{equation}
\begin{aligned}
\delta_t&=r_t+\gamma(1-d_t)V_{\mathrm{old}}(o_{t+1})-V_{\mathrm{old}}(o_t),\\
\widehat A_t&=\delta_t+\gamma\lambda(1-d_t)\widehat A_{t+1}.
\end{aligned}
\label{eq:appB_gae}
\end{equation} Nonterminal segments bootstrap from the successor value. Fixed critic targets are $\widehat R_t=V_{\mathrm{old}}(o_t)+\widehat A_t$, and the critic minimizes mean squared error without an additional factor of one half. Normalized rollout advantages enter
\begin{equation}
L^{\mathrm{clip}}(\Theta)=\mathbb E_t\!\left[
\min\{\rho_t(\Theta)\widetilde A_t,
\operatorname{clip}(\rho_t(\Theta),1-\epsilon_{\mathrm{PPO}},1+\epsilon_{\mathrm{PPO}})\widetilde A_t\}\right],
\label{eq:appB_clip}
\end{equation}
where $\rho_t=\pi_\Theta(a_t\mid o_t,m_t)/\pi_{\mathrm{old}}(a_t\mid o_t,m_t)$. Likelihood ratios and joint-action entropy use the stored rollout mask. The anchored objective and supervision are given in \eqref{eq:main_ppo_loss}--\eqref{eq:main_anchor_supervised_loss}. Unanchored policies omit the KL term and supervise only their own joint distribution. Supervised losses average confidence-weighted log likelihoods over the number of valid labels and are zero without valid labels.

\paragraph{Supplementary replay}
\label{app:replay_details}
The episode and local components of \eqref{eq:main_replay_priority}, and the priority-branch sampling probabilities, are
\begin{equation}
\begin{aligned}
p_b^E&=\exp(-[D_b^{\mathrm{tot}}]_+/\tau_D),\qquad
p_b^L=(|r_b|+\epsilon_r)^\alpha,\\
P_b&=\frac{(p_b+\epsilon_p)^{\alpha_{\mathrm{samp}}}}
{\sum_{c\in\mathcal D}(p_c+\epsilon_p)^{\alpha_{\mathrm{samp}}}}.
\end{aligned}
\label{eq:appB_priority_components}
\end{equation}
Mixed batches draw approximately 30\% from the best segments, 30\% from the worst, and 40\% through priority sampling. The best branch samples uniformly from the ten lowest-delay segments; the worst samples from the highest-delay third of its archive. Their initial actor weights are 0.8 and 1.2. Priority-branch weights are proportional to $(|\mathcal D|P_b)^{-\beta_f}$, with $\beta_f$ increasing from 0.4 to 1 over $10^5$ sampler calls. Weights are rescaled to obtain bounded actor weights $w_b^{\mathrm{rep}}$; they do not exactly correct the full mixture's sampling probability.

For stored behaviour policy $\mu_b$, the replay targets, advantages, and likelihood ratios are
\begin{equation}
\begin{aligned}
y_b^{\mathrm{rep}}&=r_b+\gamma(1-d_b)V_{\overline\Theta}(o'_b),\qquad
A_b^{\mathrm{rep}}=y_b^{\mathrm{rep}}-V_{\overline\Theta}(o_b),\\
\rho_b^{\mathrm{rep}}(\Theta)&=
\frac{\pi_\Theta(a_b\mid o_b,m_b)}{\mu_b(a_b\mid o_b,m_b)}.
\end{aligned}
\label{eq:appB_replay_target}
\end{equation}
The target parameters $\overline\Theta$ are fixed at the start of the replay update. Replay advantages are standardized when their variance permits. The actor minimizes
\begin{equation}
\begin{aligned}
L_{\mathrm{actor}}^{\mathrm{rep}}=-\frac{1}{|\mathcal B_{\mathrm{rep}}|}
\sum_{b\in\mathcal B_{\mathrm{rep}}}w_b^{\mathrm{rep}}
\min\big\{&\rho_b^{\mathrm{rep}}\widetilde A_b^{\mathrm{rep}},\\
&\operatorname{clip}(\rho_b^{\mathrm{rep}},1-\epsilon_{\mathrm{PPO}},1+\epsilon_{\mathrm{PPO}})
\widetilde A_b^{\mathrm{rep}}\big\}.
\end{aligned}
\label{eq:appB_replay_actor_loss}
\end{equation}
The critic mean squared error against $y_b^{\mathrm{rep}}$ and the entropy term are unweighted. Replay uses original masks and stored behaviour probabilities, with no MIP supervision. These supplementary updates remain partly off-policy despite likelihood clipping and sample weighting.

\FloatBarrier
\setcounter{table}{0}
\renewcommand{\thetable}{B.\arabic{table}}
\renewcommand{\theHtable}{B.\arabic{table}}
\subsection{Key parameters}
\label{app:case_parameters}

All service look-ahead times equal the decision lead time, $\Omega_k=\Omega=900$~s. Tables~\ref{tab:case_dimensions}--\ref{tab:app_case_training_parameters} collect the representation, reward, and learning settings. The fixed observation has $589=19+10\times6+34\times5+10\times34$ entries; the graph policy parses the same underlying dispatch state into global and node features and augments feasible edges with quantities derived from that state and the known road network. In particular, shortest-path travel times are explicit edge features; the MLP receives location identifiers in its fixed vector.

\begin{table}[H]
\centering
\caption{State and action dimensions}
\label{tab:case_dimensions}
\begin{tabular*}{\textwidth}{@{\extracolsep{\fill}}lrlr}
\toprule
Setting & Value & Setting & Value \\
\midrule
Candidate flights $N_C$ & 10 & Vehicles $N_V$ & 34 \\
Action slots before masking & 340 & Fixed observation dimension & 589 \\
Global features & 19 & Flight features & 6 \\
Vehicle features & 5 & Edge features & 6 \\
\bottomrule
\end{tabular*}
\end{table}

\begin{table}[H]
\centering
\caption{Reward coefficients and time scales}
\label{tab:case_reward_parameters}
\begin{tabular*}{\textwidth}{@{\extracolsep{\fill}}lrlr}
\toprule
Setting & Value & Setting & Value \\
\midrule
$\alpha_E,\bar e,\sigma_E$ & $0.5,3,4\Omega$ & $\alpha_L,\bar l,\sigma_L$ & $0.5,5,2\Omega$ \\
$\alpha_\Delta,\sigma_\Delta$ & $2,\Omega$ & $\eta$ & 0.2 \\
$\alpha_P,\alpha_N$ & $1,1$ & $\sigma_P,\sigma_N$ & $10^4,10^4$ s \\
$\lambda_O,\bar Q$ & $0.8,6$ & $\lambda_R,\zeta,\alpha_R$ & $0.35,0.7,0.8$ \\
\bottomrule
\end{tabular*}
\end{table}

Priority levels $p_k=1,2,3,4$ map to weights $\omega_k=3,2,1.5,1$, respectively. Risk uses five reference-time offsets of $-10,-5,0,+5,+10$~min around the nominal reference time. Urgency, clipping, and terminal settings are specified in \ref{app:reward_details}.

\begin{table}[H]
\centering
\caption{Learning, guidance, and replay settings}
\label{tab:app_case_training_parameters}
\begin{tabular*}{\textwidth}{@{\extracolsep{\fill}}lrlr}
\toprule
Setting & Value & Setting & Value \\
\midrule
$\gamma,\lambda$ & $0.99,0.95$ & PPO clip, epochs & $0.20,8$ \\
$c_V,c_H$ & $0.50,0.005$ & Learning rate & $10^{-5}$ \\
Mini-batch, rollout length & $64,256$ & Gradient clipping & 0.5 \\
$\lambda_G,c_{\mathrm{KL}}$ & $0.75,0.01$ & $H,K_H$ & $900$ s, $18$ \\
$c_S^0,\kappa$ & $0.20,0.001$ & $\bar G$ & 1.0 \\
$\lambda_L,\lambda_E,\lambda_{\mathrm{tr}}$ & $1,0.08,0.05$ & $\lambda_W,\lambda_P$ & $0.2,0.4$ \\
$\lambda_U,\epsilon_M$ & $2,60$ s & Replay capacity, ratio & $10^5,1$ \\
$\tau_D,\epsilon_r,\alpha$ & $4\Omega,0.1,0.5$ & $\beta$ & 0.7 \\
$\epsilon_p,\alpha_{\mathrm{samp}}$ & $10^{-6},0.6$ & Best/worst/priority mixture & $30/30/40\%$ \\
\bottomrule
\end{tabular*}
\end{table}

The MLP shared encoder is $589\to768\to384\to192$, its actor is $192\to384\to384\to340$, and its critic is $192\to192\to128\to1$. The shared encoder uses layer normalization, ReLU, and dropout. The graph branch uses 256-dimensional embeddings and three bidirectional message-passing layers. Dropout is 0.1 where applied, with layer normalization and ReLU activations. The edge-scoring actor is $774\to512\to256\to1$, where $774=3\times256+6$ combines two node embeddings, graph context, and edge features. The pooled critic is $256\to256\to1$. These heads implement \eqref{eq:main_actor_critic}. The frozen anchor is kept in evaluation mode during refinement.

\end{document}